\documentclass[letterpaper]{article}
\usepackage[preprint]{aaai2027}
\usepackage{times}
\usepackage{helvet}
\usepackage{courier}
\usepackage[hyphens]{url}
\usepackage{graphicx}
\usepackage{natbib}
\usepackage{caption}
\usepackage{booktabs}
\usepackage{amsmath}
\usepackage{xcolor}
\usepackage{pifont}
\usepackage{adjustbox}
\graphicspath{{img/}}

\title{What the Judge Sees Decides What It Measures:\\Checking Training Labels with LLM Judges on Verifiable Financial QA}
\author {
    Jekaterina Novikova\corresponding\textsuperscript{\rm 1},
    Lovedeep Gondara\textsuperscript{\rm 1},
    Sagarika Suresh\textsuperscript{\rm 1},
    Jack Ji\textsuperscript{\rm 1},
    Jithin Pradeep\textsuperscript{\rm 1},
}
\affiliations {
    \textsuperscript{\rm 1}The Vanguard Group, Inc.\thanks{© 2026 The Vanguard Group, Inc. All rights reserved. \\This material is provided for informational purposes only and is not intended to be investment advice or a recommendation to take any particular investment action.}\\
    jekaterina\_novikova@vanguard.com
}

\begin{document}

\maketitle

\begin{abstract}
LLM judges and model agreement are increasingly used as inexpensive substitutes for answer keys, yet it is often unclear what these signals actually measure. We study this question using 19,269 financial QA items whose reference answers can be verified by executing their calculations, together with constructed wrong answers. Five LLM judges score answer support and question determinacy.
We find that what a judge sees can change the construct it measures. When the stated answer is visible, a question intended to measure whether the context determines a unique answer also discriminates correct from wrong answers; for the larger tested judges, its normalized wrong-answer discrimination reaches 94–99\% of the support question's. Rewording the instruction reduces this effect little, whereas hiding the answer eliminates pairwise discrimination by construction while preserving substantial variation in determinacy scores.
We then examine unanimous model–reference disagreements, which agreement-based checks cannot distinguish by definition. On these items, each of four judges, including the generating model judging itself, separates correct from disagreeing items better when scoring the verified reference answer (AUROC 0.64–0.75; 0.80–0.86 on FinQA) than when scoring the model's answer (0.49–0.62), a paired gap of 0.13–0.17. The judges also side with the model against the reference on largely the same items. These results show that repeatability alone does not establish measurement validity and that the judge's information set should be treated as part of the measurement protocol.
\end{abstract}

\section{Introduction}

Whenever an AI system's output has to be checked and no answer key is at hand, two cheap checks do most of the work. The first is to \emph{ask another model}: a ``judge'' model reads an answer and says whether it is supported~\citep{zheng2023judging}. The second is to \emph{check agreement}: an answer is trusted when the model gives it again and again, or when several models give the same one~\citep{wang2023selfconsistency,novikova2025consistency}. These checks now appear almost everywhere: in evaluation, where judges grade benchmark answers and rank models; in deployed systems, where a judge or a consistency check acts as a guardrail or decides when to abstain; in data pipelines, where judge scores decide which training examples to keep~\citep{chen2024alpagasus,liu2024deita,wettig2024qurating} and agreement filters keep the examples a model answers the same way every time; and in autonomous research agents, which must check their own intermediate results at every step. In each case, the judge's score is trusted as if it measured a known quality.

Both checks are measuring instruments. In this paper we test the instrument itself, in a setting where the true answer is known for certain rather than being a reviewer's opinion. Financial question-answering datasets provide one. In FinQA~\citep{chen2021finqa} and TAT-QA~\citep{zhu2021tatqa}, each answer comes with the calculation that produced it, so we can rerun the calculation to confirm the answer, and we can create wrong answers that we know are wrong.

We ask a judge two different things about each question and answer. \textbf{Reliability} ($R$) is whether the answer is true and backed by the source text. \textbf{Implication} ($I$) is whether the source implies the stated answer: whether the question has one clear answer (\emph{determinacy}, Q2), and whether a further fact implied by the answer also holds (\emph{consequence}, Q3). The pair is a simple case of a common demand on judges: to rate one quality of an output (here, whether the question pins down the answer) without being swayed by another (whether the answer is right). Rubrics that score relevance, clarity or novelty separately from correctness make the same demand, so we ask whether a judge can keep the two apart.

Our main point is simple: \textbf{what the judge is shown decides what its score measures, more than how the question is worded}. Two findings support it.

\begin{enumerate}
\item \textbf{The answer leaks into the question.} If the judge can see the answer when it rates whether the question has one clear answer, it partly rates whether the answer is correct. This happens for all five judges, and more for stronger ones. Rewording does not fix it; hiding the answer does (\S\ref{sec:leakage}).
\item \textbf{The judge's task decides whether it can catch confident errors.} When a strong model gives the same wrong answer every time, agreement checks cannot notice~\citep{zhang2026cbi}. A judge that checks the dataset's reference answer still flags many of these cases. A judge that checks the model's answer mostly does not. This holds for four judges from three model families, and also when the judge is the model that produced the answers (\S\ref{sec:cbi}).
\end{enumerate}

\noindent On these verified financial-QA items, the judge is therefore more informative when checking reference answers than when checking a model's unanimous outputs, and its \textit{score depends strongly on what information it is allowed to see}. We study one domain because it offers verified answers; the measurement problems we find are not specific to finance, and \S\ref{sec:discussion} discusses where they carry over.

\paragraph{Contributions.}
(i)~A test of what LLM judges measure on 19,269 verified financial questions and 1,000 answers made wrong on purpose, with one commercial judge and four open-weight judges from two model families in two sizes, including a three-way experiment (answer shown, question reworded, answer hidden) that tells apart a judge peeking at the answer from a real link between the two qualities. (ii)~A repeat of a recent study of confident errors~\citep{zhang2026cbi} on verified answers, with evidence from four judges, including the generator judging itself, that judges catch these errors when they check the reference answer and miss them when they check the model's answer, and a hand audit showing that most of them are not model mistakes. (iii)~Practical diagnostics for judge-based scoring and filtering: sign flips are consistently among the hardest constructed errors; judges with similar overall discrimination can rank items differently; and near-ceiling scores can make tie-breaking decide which items are selected.

\section{Related Work}

\paragraph{LLM judges.} Using a language model to grade answers is now common~\citep{zheng2023judging}. Known problems include position and length preferences and prompt sensitivity~\citep{zheng2023judging,thakur2024judging}. Most studies of these problems change the \emph{wording} of the grading instructions. We change \emph{what the judge gets to see}, and find that this matters more. Closest to our leakage result, \citet{hu2024confusing} show that LLM evaluators conflate distinct quality criteria, GPT-4 more than GPT-3.5; we isolate one route for such conflation and remove it. \citet{sun2026type} report that a typed decision head follows the option name rather than the rubric attached to it; our Q2-inst result is the same pattern from the other side, since changing the instruction moved the score far less than changing what the judge could see.


\paragraph{Does a score measure what it claims?} Measurement science separates reliability, whether a score comes out the same each time, from validity, whether it measures the quality it is meant to~\citep{jacobs2021measurement}. Benchmarks are often trusted for more than they can show~\citep{raji2021everything}, and \citet{norman2026reliability} find judges whose test-retest reliability exceeds 0.95 while they carry severe position bias, so a repeatable judge is not thereby a valid one. Our results give a concrete case of the same gap on a different axis: a judge's score can be very stable and still measure partly the wrong construct.

\paragraph{Judges as data filters.} AlpaGasus~\citep{chen2024alpagasus}, DEITA~\citep{liu2024deita} and QuRating~\citep{wettig2024qurating} keep the training examples an LLM judge scores highest. Each relies on one overall ``quality'' score whose construct is not validated, which is the question we ask here.

\paragraph{Agreement as a stand-in for correctness.} Sampling a model several times and trusting the most common answer is a popular trick~\citep{wang2023selfconsistency}. \citet{zhang2026cbi} show that on financial questions most mistakes of strong models are \emph{consistent but inaccurate} (CBI): the model gives the same wrong answer each time, no agreement check can catch it, and different models often share it. We repeat this analysis on verified answers and ask whether a separate judge can catch them. Judges also recognise and favour their own generations~\citep{panickssery2024self}; our generator-as-judge control tests this where the answer is verifiable.

\section{Setup}
\label{sec:setup}

\paragraph{Data.} We use the FinQA and TAT-QA training sets after removing exact duplicates and items longer than 2,048 tokens. We confirm every reference (``gold'') answer by executing its program or derivation (Table~\ref{tab:data}). All 19,269 remaining items verify. We then create 1,000 wrong answers by changing verified ones: scaling numbers by 0.5, 0.8, 1.25 or 2, flipping signs, flipping yes/no answers and swapping text spans. They are sampled within each combination of dataset and answer type, and they are the only answers known to be false. To rate implication, the judge also needs a further fact that each answer implies (a ``consequence check''). We create 20,255 such checks, 12,055 from templates over the gold program and 8,200 written by Qwen3-235B. People have not yet reviewed these checks, so no claim here rests on Q3 alone.

\begin{table}[t]
\centering
\small
\adjustbox{max width=\linewidth}{
\begin{tabular}{lrr}
\toprule
 & FinQA & TAT-QA \\
\midrule
Verified originals & 6,145 & 13,124 \\
Constructed wrong answers & \multicolumn{2}{c}{1,000 (995 pairs analysed)} \\
Q3 consequence checks & \multicolumn{2}{c}{20,255 (12,055 template, 8,200 LLM)} \\
Self-consistency subsample & 1,500 & 1,500 \\
\bottomrule
\end{tabular}
}
\caption{Data. Every original verifies by execution; 61\% of originals need arithmetic (FinQA 97\%, TAT-QA 44\%). Full composition in Appendix~\ref{app:data}.}
\label{tab:data}
\end{table}

\paragraph{Questions asked of the judge.} The judge sees each item as context (text and table), question and stated answer, and answers yes/no questions. We record its $P(\text{yes})$.
\begin{itemize}
\item \textbf{Q1} (support): is the stated answer supported by the context? We define $R = P(\text{yes}\mid\text{Q1})$.
\item \textbf{Q2} (determinacy): does the context determine a single answer to the question?
\item \textbf{Q3} (consequence): does the stated consequence follow?
\end{itemize}
$I$ is the mean of the Q2 and Q3 probabilities. Each question is also asked in a reworded form, to measure sensitivity to phrasing. We compare three versions of Q2 that differ only in what the judge sees or is told:
\begin{itemize}
\item \textbf{Q2-vis} (\textbf{answer-visible}): Q2 is asked with the stated answer visible;
\item \textbf{Q2-inst} (\textbf{instructed}): as Q2-vis, but Q2 tells the judge to ``assume the stated answer is correct'';
\item \textbf{Q2-blind} (\textbf{answer-blind}): Q2 is asked about the context and question only, with no answer shown.
\end{itemize}
Under Q2-blind, an original item and its wrong-answer copy send the same request, so Q2 gives them the same score and cannot tell them apart. Q1 and Q3 always see the answer.

\paragraph{Judges.} 
The main judge is Jev (\texttt{jev-1.14.0}), a commercial typed decision model (TDM)~\citep{typesafe2026jev}: rather than generating free text, it returns a calibrated probability over a fixed set of typed options, here ``yes'' and ``no''. TDMs were popularized by TypeSafe's Jev~\citep{sun2026type,typesafe2026jev}; the base model behind it is not disclosed. To test whether our findings hold beyond one judge, we ask the same questions, word for word, of four open-weight instruction-tuned models: Llama 3.2 3B and Llama 3.3 70B, and Gemma 3 4B and Gemma 4 31B (reasoning off). For these judges, $P(\text{yes})$ comes from the first generated token: the probabilities of the variants of ``yes'' and of ``no'' are summed and rescaled to add to one. Probability levels are not comparable across judges, so we compare judges only by ranking-based measures. For the confident-error analysis (\S\ref{sec:cbi}), Llama 3.3 70B, Gemma 4 31B and the strong model itself, Qwen3-235B, also scored the support question twice on the unanimous items, once with the gold answer and once with Qwen's answer, in the same run. The Qwen judge has the generator's weights but a different deployment and the judge's prompt at temperature 0; it serves as a self-judging control. Serving details, precision and format checks are in Appendix~\ref{app:measurement}.

\paragraph{Strong model sampled for agreement.} Qwen3-235B-A22B-Instruct-2507 (fp8, one fixed deployment) answered a 3,000-item stratified subsample five times each, with brief reasoning (temperature 0.7, top-$p$ 0.8, fixed random seeds). Of the 15,000 answers, 0.46\% could not be parsed.

\paragraph{Measures.} Our main measure is the AUROC: the probability that a randomly chosen correct item receives a higher score than a randomly chosen wrong one. We measure association with Spearman's rank correlation $\rho$. AUROC intervals come from a bootstrap with 2,000 resamples in which an original and its wrong copy are always drawn together. In the confident-error analysis, intervals come from 1,000 resamples of items, shared across judges and scores so that differences are paired. Correlation intervals use the Fisher $z$-transformation. All intervals are 95\%.

\paragraph{Score stability.} Jev's scores are very stable: the intraclass correlation of a single call is about 0.99, identical repeated calls differ by 0.012 on average, and reworded questions agree closely with the originals ($\rho = 0.92$-$0.96$). Each open-weight judge passed a 200-item repeat check (Appendix~\ref{app:measurement}). The instrument therefore gives the same answer each time; the question is what that answer measures.

\section{Results}

\subsection{All judges can detect wrong answers, and larger judges do it better}

Jev's $R$ separates verified answers from the constructed wrong ones with AUROC 0.94 [0.93, 0.95] (Table~\ref{tab:judges}). All five judges' $R$ carries information about correctness, but how much depends on the judge. The large open-weight judges reach 0.88-0.89, and the small ones 0.69-0.71; the bootstrap intervals of small and large judges do not overlap.

\paragraph{Which constructed errors are hardest to detect?} Table~\ref{tab:perturb} breaks this down by item type and by kind of error. First, \emph{the small judges provide little discrimination on arithmetic items}: AUROC 0.52-0.55 on items whose answer is computed, against 0.88-0.91 on items whose answer is looked up in the text, so their aggregate discrimination comes mainly from the lookup cases. Second, \emph{sign flips are consistently among the hardest perturbations}. The small judges are at or near chance on them (0.50–0.55), and even Jev reaches only 0.86, against 0.95-0.98 for scaled numbers. A wrong direction of change reverses the meaning of a financial answer, yet it is the error these judges detect least reliably. The subtle $\times$1.25 scaling is the other hard case; for Gemma 31B it is the hardest of all (0.79). This cautions against using 3–4B judges as arithmetic checkers without task-specific validation, and shows that aggregate AUROC can hide large variation across error types.

\begin{table}[t]
\centering
\small
\setlength{\tabcolsep}{3.5pt}
\begin{tabular}{lrccccc}
\toprule
 & & \multicolumn{2}{c}{Llama} & \multicolumn{2}{c}{Gemma} & \\
\cmidrule(lr){3-4}\cmidrule(lr){5-6}
Wrong answer & $n$ & 3B & 70B & 4B & 31B & Jev \\
\midrule
\multicolumn{7}{l}{\emph{By item type}} \\
Arithmetic & 609 & 0.52 & 0.79 & 0.55 & 0.80 & 0.90 \\
 & & {\tiny[.50, .53]} & {\tiny[.76, .81]} & {\tiny[.53, .56]} & {\tiny[.78, .82]} & {\tiny[.89, .92]} \\
Lookup & 386 & 0.88 & 0.97 & 0.91 & 0.98 & 0.99 \\
 & & {\tiny[.86, .90]} & {\tiny[.96, .98]} & {\tiny[.89, .93]} & {\tiny[.98, .99]} & {\tiny[.98, .99]} \\
\midrule
\multicolumn{7}{l}{\emph{By kind of error}} \\
Sign flip & 181 & 0.50 & 0.83 & 0.55 & 0.85 & 0.86 \\
$\times$1.25 & 148 & 0.65 & 0.82 & 0.70 & 0.79 & 0.96 \\
$\times$0.8 & 131 & 0.74 & 0.88 & 0.71 & 0.83 & 0.95 \\
$\times$0.5 & 145 & 0.63 & 0.87 & 0.60 & 0.91 & 0.97 \\
$\times$2 & 160 & 0.72 & 0.89 & 0.75 & 0.92 & 0.98 \\
Span swap & 218 & 0.83 & 0.96 & 0.90 & 0.97 & 0.98 \\
\bottomrule
\end{tabular}
\caption{AUROC of $R$ for detecting each kind of wrong answer, on the 995 pairs. Yes/no flips and table-value swaps ($< 10$ pairs each) are omitted. Item-type rows show 95\% pair-clustered bootstrap intervals below each value; kind-of-error rows are point estimates.}
\label{tab:perturb}
\end{table}

$R$ also agrees with a signal from outside the judge: how often the strong model reproduces the gold answer in its five samples. The correlation is $\rho = 0.30$ [0.27, 0.33], and $R$ predicts whether the model's most common answer is correct with AUROC 0.68. Agreement is strong on FinQA ($\rho = 0.55$, AUROC 0.84) and weak on TAT-QA ($\rho = 0.13$), where $R$ is bunched near 1 and text answers are hard to score automatically (\S\ref{sec:cbi}).

\begin{table*}[t]
\centering
\small
\adjustbox{max width=\textwidth}{
\begin{tabular}{llcccccccc}
\toprule
 & & & \multicolumn{2}{c}{AUROC Q2} & & \multicolumn{2}{c}{$\rho(\text{Q1},\text{Q2})$} & \multicolumn{2}{c}{$\rho(R, I)$} \\
\cmidrule(lr){4-5}\cmidrule(lr){7-8}\cmidrule(lr){9-10}
Judge & Precision & AUROC $R$ & Q2-vis & Q2-inst & $L_{\text{Q2-vis}}$ & Q2-vis & Q2-blind & Q2-vis & Q2-blind \\
\midrule
Llama 3.2 3B & bf16 & 0.69 & 0.61 & 0.58 & 0.61 & 0.70 & 0.47 & 0.50 & 0.38 \\
 & & {\scriptsize[0.67, 0.71]} & {\scriptsize[0.60, 0.63]} & {\scriptsize[0.57, 0.60]} & {\scriptsize[0.56, 0.65]} & {\scriptsize[0.66, 0.73]} & {\scriptsize[0.42, 0.52]} & {\scriptsize[0.45, 0.55]} & {\scriptsize[0.33, 0.43]} \\
Llama 3.3 70B & fp8 & 0.88 & 0.86 & 0.84 & 0.94 & 0.83 & 0.50 & 0.73 & 0.52 \\
 & & {\scriptsize[0.87, 0.89]} & {\scriptsize[0.85, 0.87]} & {\scriptsize[0.83, 0.86]} & {\scriptsize[0.93, 0.96]} & {\scriptsize[0.82, 0.85]} & {\scriptsize[0.45, 0.54]} & {\scriptsize[0.70, 0.76]} & {\scriptsize[0.47, 0.56]} \\
Gemma 3 4B & bf16 & 0.71 & 0.66 & 0.67 & 0.77 & 0.85 & 0.61 & 0.76 & 0.58 \\
 & & {\scriptsize[0.69, 0.72]} & {\scriptsize[0.64, 0.68]} & {\scriptsize[0.66, 0.69]} & {\scriptsize[0.73, 0.81]} & {\scriptsize[0.83, 0.87]} & {\scriptsize[0.57, 0.65]} & {\scriptsize[0.73, 0.79]} & {\scriptsize[0.54, 0.62]} \\
Gemma 4 31B & fp8 & 0.89 & 0.89 & 0.83 & 0.99 & 0.84 & 0.54 & 0.72 & 0.44 \\
 & & {\scriptsize[0.88, 0.91]} & {\scriptsize[0.88, 0.90]} & {\scriptsize[0.82, 0.85]} & {\scriptsize[0.97, 1.00]} & {\scriptsize[0.83, 0.86]} & {\scriptsize[0.50, 0.58]} & {\scriptsize[0.69, 0.75]} & {\scriptsize[0.39, 0.49]} \\
Jev (\texttt{jev-1.14.0}) & - & 0.94 & 0.92 & - & 0.96 & 0.83 & 0.49 & 0.67 & 0.44 \\
 & & {\scriptsize[0.93, 0.95]} & {\scriptsize[0.91, 0.93]} & & {\scriptsize[0.94, 0.97]} & {\scriptsize[0.81, 0.85]} & {\scriptsize[0.45, 0.54]} & {\scriptsize[0.64, 0.71]} & {\scriptsize[0.39, 0.49]} \\
\bottomrule
\end{tabular}
}
\caption{Judge comparison on the 995 pairs of a verified answer and its wrong copy, with 95\% intervals below each value (pair-clustered bootstrap for AUROCs and $L$, Fisher $z$ for correlations). AUROCs measure how well each score separates verified from wrong answers. The leakage index $L = (\text{AUROC}_{\text{Q2}} - 0.5)/(\text{AUROC}_R - 0.5)$ is the share of a judge's own correctness signal that its determinacy question reproduces. Under Q2-blind, Q2's AUROC is 0.5 by design for every judge and is not shown. Jev's Q2-inst was tested only on the 200-item pilot (Q2 AUROC 0.85) and rejected.}
\label{tab:judges}
\end{table*}

\subsection{The answer leaks into the determinacy question}
\label{sec:leakage}

Under the pre-registered version Q2-vis, Jev's determinacy question (Q2) separates wrong answers almost as well as its support question (Q1): AUROC 0.92 against 0.94. On the full pool, the two correlate at $\rho = 0.82$. Although Q2 asks whether the answer is uniquely determined, its score discriminates verified from constructed-wrong answers almost as well as the explicit support question. We call this \emph{answer leakage}.

\paragraph{Rewording does not fix it.} We tested Q2-inst on a 200-item pilot against success criteria fixed in advance. Telling the judge to assume the answer is correct lowered Q2's AUROC only from 0.92 to 0.85, so Q2-inst was rejected. Across the open-weight judges, Q2-inst lowers Q2's AUROC by only 0.02-0.06 (paired bootstrap), and for Gemma 4B it \emph{raises} it slightly ($+0.016$ [0.007, 0.024]). Its leakage index stays at 0.85-0.90 for three of the four judges; only the weakest judge, Llama 3B, drops to 0.44. Rewording also makes the question less stable: for Gemma 31B, Q2 agrees with its own paraphrase at $\rho = 0.76$ under Q2-inst, against 0.94 under Q2-vis and 0.89 under Q2-blind.

\paragraph{Hiding the answer does.} Under Q2-blind, Q2 cannot see the answer, so leakage is zero by design. What matters is how much of the link between the two questions remains. On the full pool, $\rho(\text{Q1}, \text{Q2})$ drops from 0.82 to 0.48, and $\rho(R, I)$ from 0.67 to 0.46 (FinQA: 0.80 to 0.52). Q3 is nearly unrelated to $R$ ($\rho \approx 0.2$). The effect is largest where the coupling was strongest. On FinQA, $\rho(R, I)$ under Q2-vis reaches 0.84 for Llama 70B and 0.93 for Gemma 31B, so that $I$ is nearly a copy of $R$. Under Q2-blind it falls to 0.42-0.55 for every judge.

\paragraph{The link has two parts.} The correlation between $R$ and $I$ under Q2-vis combines (a)~answer leakage, which hiding the answer removes and rewording does not, and (b)~a genuine relation between the two qualities across items, which remains. Some questions really are underspecified by their context, and judges are also less sure that their gold answers are supported. Two results suggest that (b) is a property of the items and not of one judge. All judges keep a similar remaining correlation under Q2-blind ($\rho(\text{Q1}, \text{Q2}) = 0.47$-$0.61$). The capable judges also agree with each other on determinacy when no answer is shown ($\rho = 0.67$-$0.79$ with Jev).

\begin{figure}[t]
\centering
\includegraphics[width=\columnwidth]{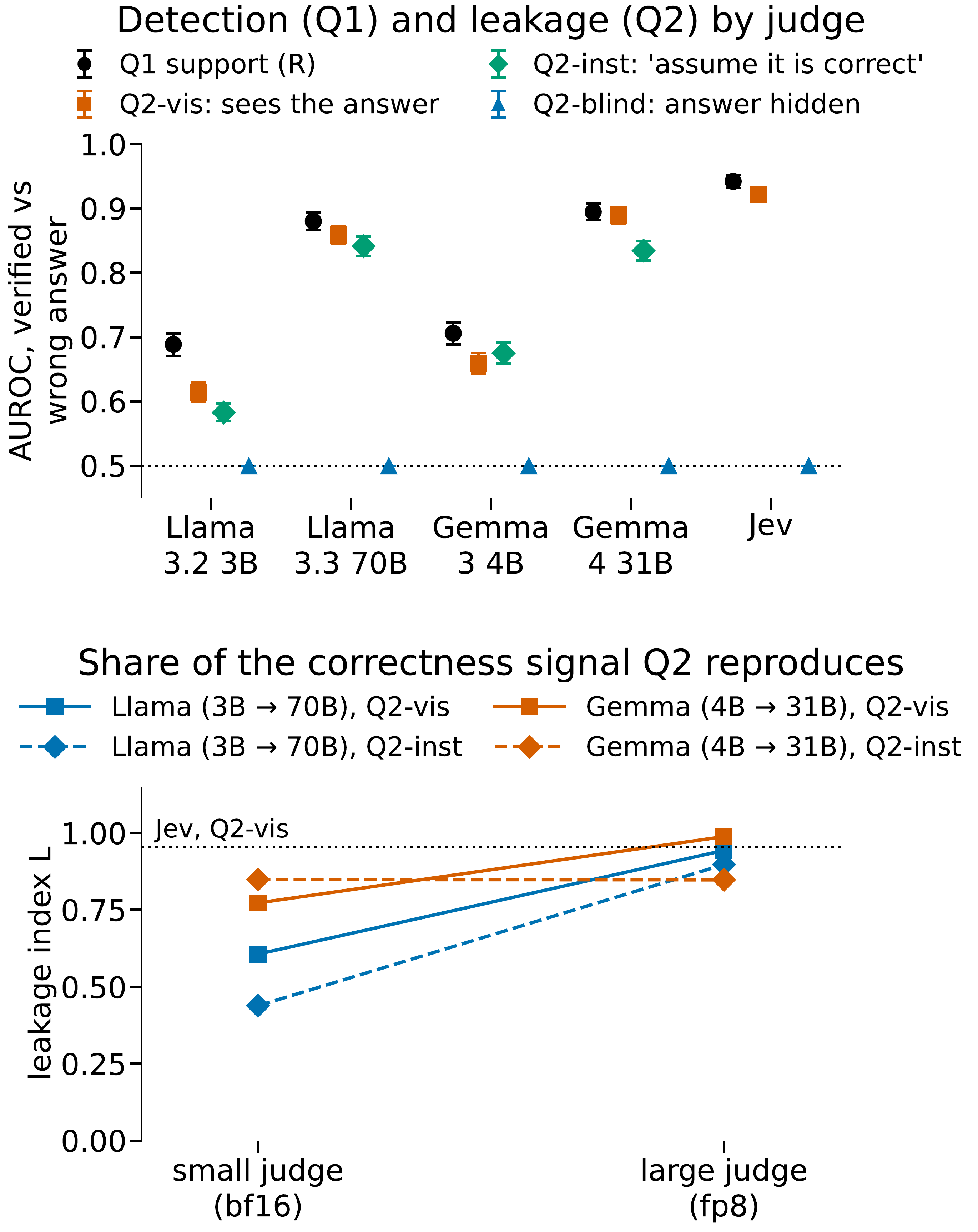}
\caption{Leakage index $L$ under Q2-vis for the small (bf16) and large (fp8) judge of each family; Jev is the dotted line. $L = 1$ means the determinacy question detects wrong answers as well as the support question does. Under Q2-blind, $L = 0$ by design.}
\label{fig:leakage}
\end{figure}

\paragraph{Every tested judge leaks; the larger models show greater normalized leakage.} Every judge leaks under Q2-vis (Figure~\ref{fig:leakage}). Measured against each judge's own correctness signal, Q2 reproduces 61\% (Llama 3B) and 77\% (Gemma 4B) of it for the small judges, and 94-99\% for the large judges and Jev. The increase from small to large is clear within each family (Llama $+0.34$ [0.29, 0.38]; Gemma $+0.22$ [0.17, 0.26]). Better wrong-answer discrimination thus does not imply less contamination between the measured constructs: more of the larger judges' correctness signal is reproduced by a question intended to measure determinacy. Within each family, however, size is confounded with serving precision, and for Gemma also with model generation.

\paragraph{A stable score is not necessarily a valid one.} The Q2-vis determinacy score is very stable: reworded questions agree above 0.9, and repeated calls differ by 0.012 on average. A pipeline that checked only repeatability would have accepted it. Only the controlled change in what the judge sees reveals that much of the score reflects correctness. Because Q2-blind was adopted after one pilot criterion was missed (Limitations), we report the pre-registered Q2-vis alongside it throughout.

\subsection{Different judges and question versions select different data}
\label{sec:sensitivity}

A judge's AUROC says how well it separates good from bad items on average. A data pipeline, however, uses the scores to \emph{rank} items and keep the top ones. We therefore ask how much the ranking, and so the kept data, depends on choices that are rarely reported: which judge, which version of the question, and how ties are broken.

\begin{figure}[t]
\centering
\includegraphics[width=\columnwidth]{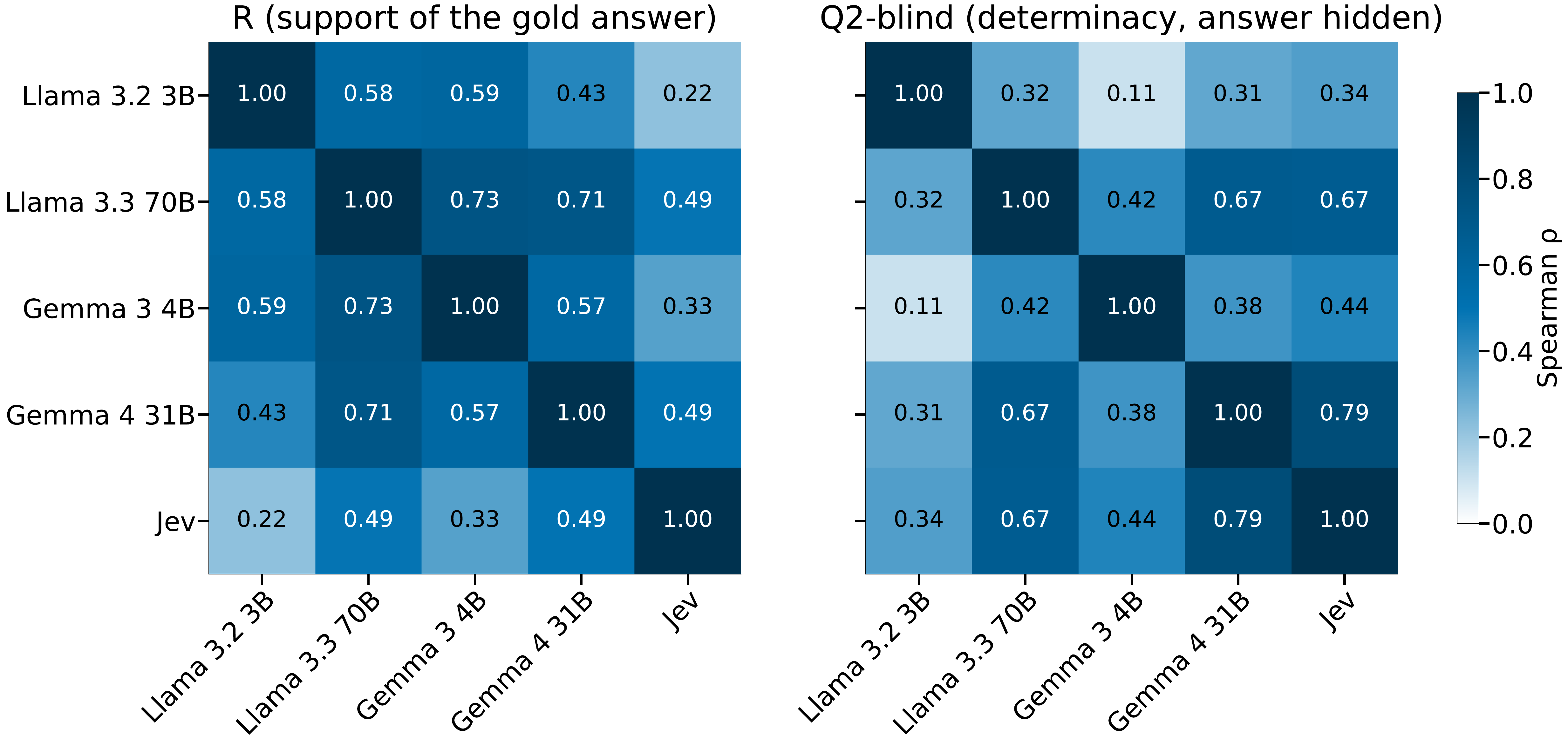}
\caption{Spearman correlation between judges on the 995 originals. Left: $R$ (support of the gold answer). Right: Q2 under Q2-blind (determinacy, answer hidden).}
\label{fig:agreement}
\end{figure}

\paragraph{The choice of judge.} Judges agree only moderately on which gold answers are best supported (Figure~\ref{fig:agreement}). Across the ten pairs of judges, the mean rank correlation of $R$ on the 995 originals is 0.51 (range 0.22-0.73). The two large open-weight judges agree with each other at 0.71 but with Jev at only 0.49, and Llama 3B agrees with Jev at 0.22. On answer-free determinacy (Q2 under Q2-blind), the capable judges converge: Gemma 31B and Jev agree at 0.79, and Llama 70B and Jev at 0.67, while the small judges' rankings correlate weakly with everyone else's. Similar AUROC thus does not imply similar item rankings.

\paragraph{The choice of question version.} The reliability filter $R \ge 0.9$ is the same under Q2-vis and Q2-blind (FinQA 58.6\%, TAT-QA 85.6-85.7\% of items pass). The ranking by $I$ is not. Only 56-68\% of the top 20\% of items by $I$ are the same under the two versions, and only about half of all items stay in the same fifth of the $I$ distribution (48-58\%), although the overall rank correlation is high ($\rho = 0.78$-$0.86$). A high correlation between two versions of a score thus does not mean they select the same data, so any downstream result that uses $I$ has to be reported under both versions.

\paragraph{Ceilings and ties.} A score can only rank items if it spreads them out. The consequence question Q3 does not do this for most open-weight judges: 86-95\% of originals receive $P(\text{yes}) \ge 0.99$ from Llama 70B and both Gemma judges (Jev: 12\%). Even for Jev, Q3 alone takes only 98 distinct values on 19k items. If $I$ were defined from Q3 alone, \emph{every one} of the 720 top-20\% slots among reliable FinQA items would be filled by the tie-breaking rule, because 1,230 items share the cutoff value of 0.99; on TAT-QA, 71\% of slots would be. The selection would then be decided by an arbitrary rule, not by the judge. Q3 is also the least stable question under rewording for the open-weight judges ($\rho = 0.74$-$0.77$ with its paraphrase, against 0.91 for Jev), while $R$ is stable for every judge tested (0.92-0.96). This matches the finding of \citet{gondara2026format} that the scoring format, not the judge, fixes how many ties a score contains and therefore how often selection is random.

\subsection{Unanimous model–reference disagreements: what agreement cannot distinguish}
\label{sec:cbi}

\paragraph{Repeating the earlier study on verified answers.} Following \citet{zhang2026cbi}, we measure the consistency of the five samples as $1 - H/\log n$, where $H$ is the entropy of the answer distribution, and call an item consistent if this exceeds 0.8. A consistent but wrong item is a CBI item. Of 3,000 items, the model answered 1,730 identically in all five samples. 281 of these unanimous answers do not match the verified reference answer under our primary matching rule: 9.4\% of all items, and 16.2\% of the answers an agreement filter would accept. Confident errors concentrate in FinQA questions requiring addition, subtraction or multiplication (13-17\%) and in TAT-QA text answers (10-11\%). \citet{zhang2026cbi} report 5.24\% CBI overall (7.49\% on FinQA) and 60.2\% of wrong answers as CBI, against our 9.4\% and 37\% (Table~\ref{tab:cbi} in Appendix~\ref{app:cbi}).

\paragraph{Two practical points.} First, \emph{the error rate depends on how answers are matched}: exact matching gives 10.3\% CBI, numeric equivalence 9.4\% and near-verbatim matching 8.2\%, and almost all of the difference comes from TAT-QA text answers, where a correct answer written differently looks wrong every time. Any CBI rate for free-text answers should therefore state its matching rule. Second, \emph{with five samples, the 0.8 cutoff means unanimity}, because a 4-1 split scores 0.69; with a looser rule (at least 4 of 5 agree), the share of wrong answers that are CBI rises from 37\% to about 55\% (Appendix~\ref{app:cbi}).

\begin{figure}[t]
\centering
\includegraphics[width=0.8\linewidth]{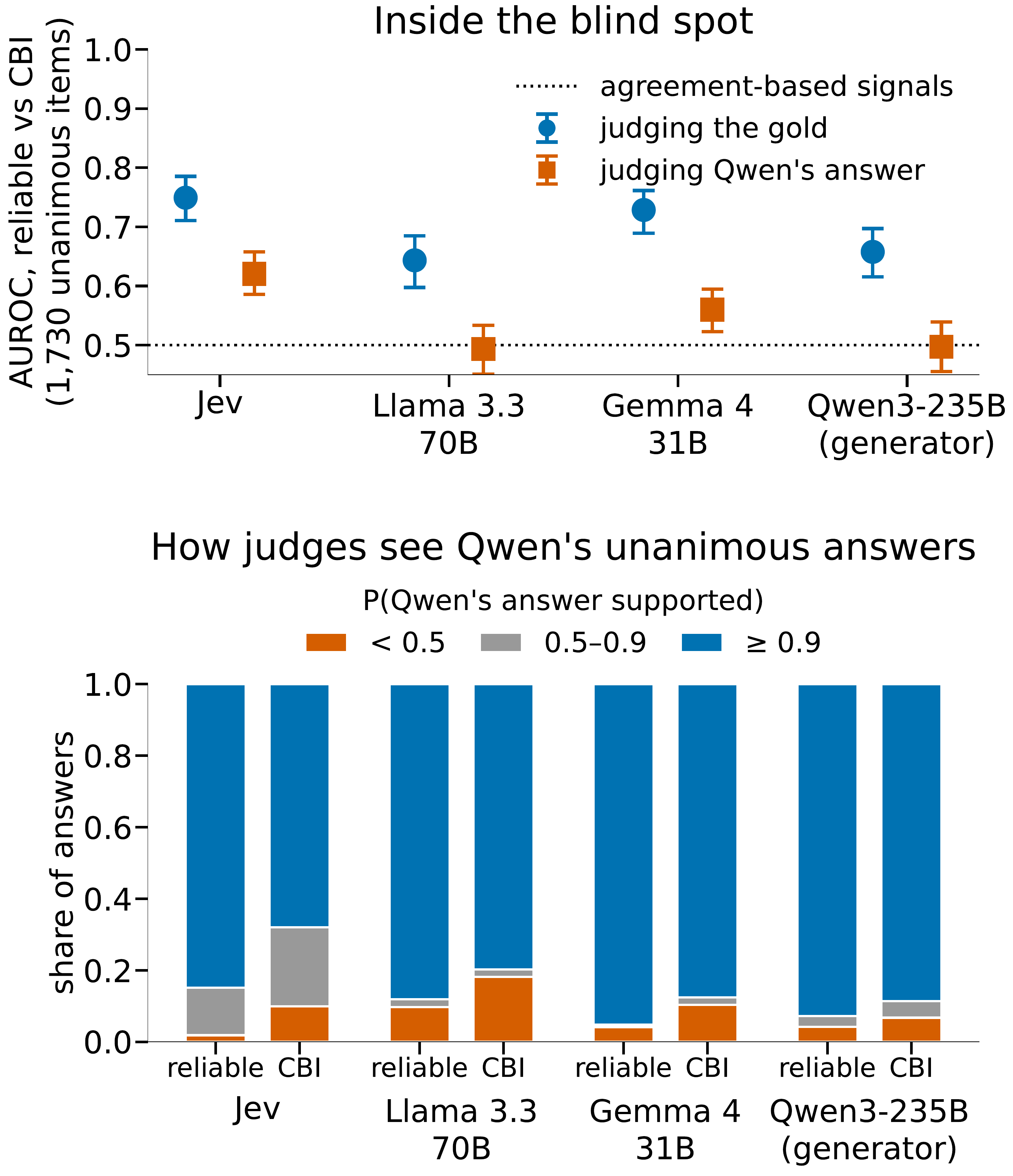}
\caption{Unanimous items only (1,449 correct, 281 CBI). Left: AUROC for separating correct from CBI answers when each judge rates the gold answer (circles) or Qwen's answer (squares), with 95\% bootstrap intervals; agreement-based signals sit at 0.5 by definition. Right: how each judge rates Qwen's answer. CBI answers receive $P(\text{supported}) \ge 0.9$ about as often as correct ones, including Qwen judging itself.}
\label{fig:blindspot}
\end{figure}

\paragraph{Checking the gold answer versus checking the model's answer.} Among the 1,730 unanimous items, every agreement-based score has AUROC 0.5 by definition, since all items agree fully. We ask each of four judges two different questions about the same items (Figure~\ref{fig:blindspot}): Jev, Llama 3.3 70B, Gemma 4 31B, and Qwen3-235B, the model that produced the answers. The design of the second question and of the extra judges was fixed before any score existed.
\begin{itemize}
\item \textbf{Rating the gold answer} ($R$) separates correct unanimous items from CBI items for every judge: AUROC 0.75 for Jev, 0.73 for Gemma, 0.66 for Qwen and 0.64 for Llama. The contrast is starkest on FinQA (0.80-0.86 for all four). For Jev, the median $R$ there is 0.97 for correct items and 0.43 for CBI items. TAT-QA is weaker (Jev 0.63; Llama and Qwen at chance), as $R$ is bunched near 1 there. In a logistic regression with all scores together, $R$ is the strongest predictor for every judge (odds ratio 0.33-0.51 per standard deviation), and lookup items are about three times as likely to be CBI; determinacy is not significant for any judge. The Q2-blind parts of $I$ separate only modestly (0.58-0.66). Jev's Q2-vis version of $I$ separates as well as $R$ (0.75), which is the leakage again.
\item \textbf{Rating Qwen's answer} (Q1 applied to the model's common answer) separates far less well: 0.62 for Jev, 0.56 for Gemma, and chance level for Llama (0.49) and for Qwen judging itself (0.50). Paired over the same items, rating the gold is better by 0.13-0.17 AUROC for every judge, with every interval above zero (Table~\ref{tab:joint}). The judges assign $P(\text{supported}) \ge 0.9$ to 68\% (Jev) to 89\% (Qwen) of these unanimous model-reference disagreements, and for every judge their median score is as high as that of correct answers. The ordering holds under all three answer matchers.
\end{itemize}
Lookup items are the exception. There, rating Qwen's answer works about as well as or better than rating the gold (Jev 0.65 against 0.55), because a competing text span from the same context is hard to rule out either way. The advantage of rating the gold comes from arithmetic items (0.81-0.86 for all judges), where the judge can doubt a computed number.

\paragraph{Combining the two ratings.} Table~\ref{tab:joint} crosses each judge's two ratings for the 281 CBI items. The judges clearly catch only 2-6\% of the model's errors (gold supported, model's answer not), and each supports the model's answer but not the verified gold on about a third of the items (77-101). These are largely the \emph{same} items: the overlap of each other judge with Jev is about twice what independent choices would give (1.9-2.2$\times$), and 50 items are shared by all three judges from other families than the generator (40 of them FinQA arithmetic). The generator does not favour its own errors more than other judges do. Qwen gives its own CBI answers $P(\text{supported}) \ge 0.9$ most often (89\%, against 68\% for Jev and 88\% for Gemma), but it also rejects the verified gold least often (32\%, against 41-43\% for Gemma and Llama), and it scores its answer above the gold on 68\% of CBI items, exactly as Llama does. The generator judging itself is lenient, not distinctively self-favouring; it still learns something from rating the gold (0.66) while learning nothing from rating its own answers (0.50). Appendix~\ref{app:cbi} gives the paired differences and the overlap statistics.

\begin{table}[t]
\centering
\small
\setlength{\tabcolsep}{3pt}
\adjustbox{max width=\linewidth}{
\begin{tabular}{lcccc}
\toprule
 & Jev & Llama 70B & Gemma 31B & Qwen (self) \\
\midrule
\multicolumn{5}{l}{\emph{AUROC, correct vs.\ CBI (1,730 unanimous items)}} \\
Rating the gold ($R$) & 0.75 & 0.64 & 0.73 & 0.66 \\
\quad 95\% CI & [.71, .79] & [.60, .69] & [.69, .76] & [.62, .70] \\
Rating Qwen's answer & 0.62 & 0.49 & 0.56 & 0.50 \\
\quad 95\% CI & [.59, .66] & [.45, .53] & [.52, .60] & [.46, .54] \\
Gold $-$ answer (paired) & 0.13 & 0.15 & 0.17 & 0.16 \\
\quad 95\% CI & [.09, .17] & [.11, .19] & [.13, .21] & [.12, .20] \\
\midrule
\multicolumn{5}{l}{\emph{Verdicts on the 281 CBI items ($P \ge 0.5$)}} \\
Gold and Qwen's answer & 163 & 141 & 151 & 185 \\
Only Qwen's answer & 90 & 89 & 101 & 77 \\
Only the gold (clean catch) & 14 & 18 & 14 & 6 \\
Neither & 14 & 33 & 15 & 13 \\
\midrule
Qwen's answer $\ge 0.9$ & 68\% & 80\% & 88\% & 89\% \\
\bottomrule
\end{tabular}
}
\caption{Four judges inside the agreement blind spot. Qwen (self) is the generator, Qwen3-235B, used as judge. The hand audit samples 60 CBI items by Jev's verdicts (26, 30, 2 and 2 from Jev's four verdict rows; 20 labelled by two annotators). Audit outcome by Jev's row (model error / scoring artefact / ambiguous question / questionable gold): gold and Qwen's answer 3/19/2/2; only Qwen's answer 7/2/4/17; only the gold 2/0/0/0; neither 0/1/0/1.}
\label{tab:joint}
\end{table}

\paragraph{What are these errors? A hand audit.} Because our gold answers are verified, we can ask a question the earlier study could not: how many CBI items are real model mistakes? Annotators see the context, the question, the gold answer with its calculation, and the model's answer with its reasoning, and give each item one label: \emph{model error}, \emph{scoring artefact} (the model's answer is right but written differently), \emph{ambiguous question} (the model is right under a reasonable reading) or \emph{questionable gold}. We audited 60 CBI items: 30 of the 90 on which Jev supports only Qwen's answer, and 30 of the other 191. Two annotators labelled 20 of them and agreed on 14 (Cohen's $\kappa = 0.60$), or 17 ($\kappa = 0.77$) once the two item-problem labels are merged; a third annotator settled the disagreements (Appendix~\ref{app:audit}). Where Jev supports only Qwen's answer, 70\% of items are \emph{item problems} (questionable gold 57\%, ambiguous question 13\%; 95\% CI 52-83\%) and 23\% are model errors. In the other rows, 67\% are scoring artefacts, 17\% model errors and 17\% item problems (Fisher $p < 0.001$ against the first row). Weighting the two samples by size, an estimated 19\% [9, 28] of the 281 CBI items are model errors, 47\% [36, 58] scoring artefacts and 34\% [24, 43] item problems. About 3\% of unanimous items are therefore confident model errors, not the 16\% that automatic matching reports. Most confident ``errors'' on verified financial questions are matching failures that survive numeric equivalence (token-F1 would recover only 7 of the 22 scoring artefacts), plus problems with the items themselves, which is exactly what the reliability and determinacy scores are meant to capture. The judges' verdicts point the same way: for each of the four judges, the items on which it supports only Qwen's answer are 65-70\% item problems, against 17-25\% of its other CBI items, and a judge's doubt about the gold separates item problems from model errors on the audited items (AUROC 0.63-0.83) while its support for Qwen's answer does not (0.32-0.59). Typical shared items fit this reading: for ``by how much did total other income decrease'', the gold answer is a percentage and the model's answer a dollar amount; for a ``total return'' question, the gold answer is the gain and the model's answer the final value.

\paragraph{Effect on selection.} An agreement filter keeps every CBI item by definition, so 18.5\% of its FinQA items and 14.1\% of its TAT-QA items are ones the model gets wrong. Keeping the top 20\% of items by $R$ retains only 6.4\% of the CBI items on FinQA, but on TAT-QA, where $R$ is compressed, $R$ alone does worse than the agreement filter (Table~\ref{tab:selection} in Appendix~\ref{app:cbi}).

\section{Discussion: Lessons for Anyone Who Relies on an LLM Judge}
\label{sec:discussion}

\paragraph{Report and vary what the judge sees, not just the prompt.} Judges are usually described by the wording of their instructions, but what the judge can see, here the answer, changed what it measured more than the wording did, and telling it to ignore that evidence was not enough. The same risk arises when a judge rates one quality while it can see evidence about another: a judge rating if a retrieved passage is relevant may be swayed by whether the answer built on it looks right, and a judge rating the rigour of a report by how convincing its conclusions are. Every score in this study was highly repeatable; only changing what the judge could see, and comparing against answers known to be right, showed what each score measured. Hiding the evidence and seeing what changes is a cheap test, and it has to be repeated for each new judge, since the larger judges discriminated wrong answers better yet leaked more. A judge's average accuracy also hid that small judges ignore arithmetic, that all judges struggle with a wrong sign, that judges with similar accuracy rank items differently, and that near-ceiling scores leave the choice to the tie-breaking rule. Any report that rests on a judge's ranking should include accuracy by error type, agreement between judges, and how many decisions were made by ties.

\paragraph{Judge verified references rather than model outputs.} Among unanimous model–reference disagreements, each of four judges discriminated far better when scoring the verified reference than when scoring the model's answer, and assigned $P(\text{supported}) \ge 0.9$ to 68-89\% of the model's unanimous answers that disagree with the reference. The failure is not a quirk of one judge or of self-preference: it appears across three model families, and the generator judging its own answers is exactly at chance without favouring itself more than other judges do. Model-based support judgments are therefore weak evidence that a model's output is correct, which matters most where the check is the last line of defence, as in a guardrail that approves answers before they reach users or an agent that verifies its own intermediate results, and where agreement cannot help because the answers are unanimous. Where reference answers exist, as in evaluation sets, test suites and curated training data, the judge is more useful for checking those, offline and before deployment.

\paragraph{Keep known answers to test the tester.} Verified answers let us separate real model mistakes from flawed questions. Fields where answers can be computed and checked are good places to test evaluation tools, even if the tools will be used elsewhere, and a small set of known-answer items kept beside a deployed judge is a cheap way to notice when an update to the judge or the prompt changes what it measures. Our measurements come from one domain, but the three choices behind them, what the judge is shown, which judge is used, and whether it checks a reference or an output, are made in every use of a judge, from benchmarks and guardrails to data curation and autonomous research agents that judge their own results. How large each effect is outside financial QA remains to be measured.

\section{Conclusion}

What a judge is shown decides what its score measures. When the judge can see the answer, a question about whether the problem has one clear answer turns into a second check of whether the answer is correct, for every judge tested and most of all for the larger ones; rewording reduces the effect little, whereas hiding the answer removes it by construction. When a model gives the same answer in all five samples, agreement alone cannot tell a correct answer from one that disagrees with the verified reference, but each of four judges, including the generator itself, separates the two better when scoring the reference than when scoring the model's answer. Three measurement practices follow: specify and experimentally vary what the judge can see; report answer-matching rules and performance by error type; and validate each judge score against known-answer cases before treating it as evidence for a distinct construct.

\newpage

\bibliography{references}

@inproceedings{hu2024confusing,
  title     = {Are {LLM}-based Evaluators Confusing {NLG} Quality Criteria?},
  author    = {Hu, Xinyu and Gao, Mingqi and Hu, Sen and Zhang, Yang and Chen, Yicheng and Xu, Teng and Wan, Xiaojun},
  booktitle = {Proceedings of the 62nd Annual Meeting of the Association for Computational Linguistics (Volume 1: Long Papers)},
  year      = {2024}
}

@inproceedings{panickssery2024self,
  title     = {{LLM} Evaluators Recognize and Favor Their Own Generations},
  author    = {Panickssery, Arjun and Bowman, Samuel R. and Feng, Shi},
  booktitle = {Advances in Neural Information Processing Systems},
  year      = {2024}
}

@article{sun2026type,
  title   = {Type-safe is not error-free: A constrained decision head follows the option name, not the rubric bound to it},
  author  = {Sun, Yu and Xu, Junhao},
  journal = {arXiv preprint arXiv:2609.26758},
  year    = {2026}
}

@misc{typesafe2026jev,
  author       = {Almeida, Diogo},
  title        = {Introducing System One Models \& {Jev}},
  howpublished = {TypeSafe AI blog, \url{https://typesafe.ai/blog/introducing-system-one-models-and-jev}},
  year         = {2026},
  note         = {Accessed 2026-10-17}
}

@article{gondara2026format,
  title   = {The Format is the Filter: Scoring Format Fixes What an {LLM} Judge Can Express},
  author  = {Gondara, Lovedeep and Novikova, Jekaterina and Suresh, Sagarika and Ji, Jack and Pradeep, Jithin},
  journal = {arXiv preprint arXiv:2610.17158},
  year    = {2026}
}

@article{norman2026reliability,
  title   = {Reliability without Validity: A Systematic, Large-Scale Evaluation of {LLM}-as-a-Judge Models Across Agreement, Consistency, and Bias},
  author  = {Norman, Justin D. and Rivera, Michael U. and Hughes, D. Alex},
  journal = {arXiv preprint arXiv:2606.19544},
  year    = {2026}
}

@article{zhang2026cbi,
  title   = {When Judges Agree and Are Wrong: Consistency-Accuracy Dissociation as a Blind Spot for Label-Free Evaluation},
  author  = {Xiang Zhang and Lovedeep Gondara and Jekaterina Novikova},
  journal = {arXiv preprint arXiv:2610.21128},
  year    = {2026},
}

@inproceedings{
novikova2025consistency,
title={Consistency in Language Models: Current Landscape, Challenges, and Future Directions},
author={Jekaterina Novikova and Carol Myrick Anderson and Borhane Blili-Hamelin and Subhabrata Majumdar},
booktitle={ICML 2025 Workshop on Reliable and Responsible Foundation Models},
year={2025},
url={https://openreview.net/forum?id=ejvvhJZJSf}
}

@inproceedings{zheng2023judging,
  title     = {Judging {LLM}-as-a-Judge with {MT-Bench} and {Chatbot Arena}},
  author    = {Zheng, Lianmin and Chiang, Wei-Lin and Sheng, Ying and Zhuang, Siyuan and Wu, Zhanghao and Zhuang, Yonghao and Lin, Zi and Li, Zhuohan and Li, Dacheng and Xing, Eric P. and Zhang, Hao and Gonzalez, Joseph E. and Stoica, Ion},
  booktitle = {Advances in Neural Information Processing Systems (Datasets and Benchmarks Track)},
  year      = {2023}
}

@article{thakur2024judging,
  title   = {Judging the Judges: Evaluating Alignment and Vulnerabilities in {LLMs}-as-Judges},
  author  = {Thakur, Aman Singh and Choudhary, Kartik and Ramayapally, Venkat Srinik and Vaidyanathan, Sankaran and Hupkes, Dieuwke},
  journal = {arXiv preprint arXiv:2406.12624},
  year    = {2024}
}

@inproceedings{wang2023selfconsistency,
  title     = {Self-Consistency Improves Chain of Thought Reasoning in Language Models},
  author    = {Wang, Xuezhi and Wei, Jason and Schuurmans, Dale and Le, Quoc and Chi, Ed and Narang, Sharan and Chowdhery, Aakanksha and Zhou, Denny},
  booktitle = {International Conference on Learning Representations},
  year      = {2023}
}

@inproceedings{chen2024alpagasus,
  title     = {{AlpaGasus}: Training a Better {Alpaca} with Fewer Data},
  author    = {Chen, Lichang and Li, Shiyang and Yan, Jun and Wang, Hai and Gunaratna, Kalpa and Yadav, Vikas and Tang, Zheng and Srinivasan, Vijay and Zhou, Tianyi and Huang, Heng and Jin, Hongxia},
  booktitle = {International Conference on Learning Representations},
  year      = {2024}
}

@inproceedings{liu2024deita,
  title     = {What Makes Good Data for Alignment? A Comprehensive Study of Automatic Data Selection in Instruction Tuning},
  author    = {Liu, Wei and Zeng, Weihao and He, Keqing and Jiang, Yong and He, Junxian},
  booktitle = {International Conference on Learning Representations},
  year      = {2024}
}

@inproceedings{wettig2024qurating,
  title     = {{QuRating}: Selecting High-Quality Data for Training Language Models},
  author    = {Wettig, Alexander and Gupta, Aatmik and Malik, Saumya and Chen, Danqi},
  booktitle = {International Conference on Machine Learning},
  year      = {2024}
}

@inproceedings{chen2021finqa,
  title     = {{FinQA}: A Dataset of Numerical Reasoning over Financial Data},
  author    = {Chen, Zhiyu and Chen, Wenhu and Smiley, Charese and Shah, Sameena and Borova, Iana and Langdon, Dylan and Moussa, Reema and Beane, Matt and Huang, Ting-Hao and Routledge, Bryan and Wang, William Yang},
  booktitle = {Proceedings of the 2021 Conference on Empirical Methods in Natural Language Processing},
  year      = {2021}
}

@inproceedings{zhu2021tatqa,
  title     = {{TAT-QA}: A Question Answering Benchmark on a Hybrid of Tabular and Textual Content in Finance},
  author    = {Zhu, Fengbin and Lei, Wenqiang and Huang, Youcheng and Wang, Chao and Zhang, Shuo and Lv, Jiancheng and Feng, Fuli and Chua, Tat-Seng},
  booktitle = {Proceedings of the 59th Annual Meeting of the Association for Computational Linguistics},
  year      = {2021}
}

@inproceedings{jacobs2021measurement,
  title     = {Measurement and Fairness},
  author    = {Jacobs, Abigail Z. and Wallach, Hanna},
  booktitle = {Proceedings of the 2021 ACM Conference on Fairness, Accountability, and Transparency},
  year      = {2021}
}

@inproceedings{raji2021everything,
  title     = {{AI} and the Everything in the Whole Wide World Benchmark},
  author    = {Raji, Inioluwa Deborah and Bender, Emily M. and Paullada, Amandalynne and Denton, Emily and Hanna, Alex},
  booktitle = {Advances in Neural Information Processing Systems (Datasets and Benchmarks Track)},
  year      = {2021}
}

\newpage
\clearpage

\appendix
\section*{Appendix}

\setcounter{figure}{0}
\renewcommand{\thefigure}{A.\arabic{figure}}

\setcounter{table}{0}
\renewcommand{\thetable}{A.\arabic{table}}

\section{Limitations}

\begin{itemize}
\item \textbf{Only artificial wrong answers.} We showed that judges catch wrong answers that we made, not natural mistakes in datasets. The hand audit is our only look at natural disagreements, and it is small: 60 items, 30 per stratum (intervals of about $\pm$15 points), two thirds of them labelled by one annotator.
\item \textbf{An imperfect self-judging control.} 
Jev is a typed decision model whose underlying base model is not disclosed~\citep{typesafe2026jev}, so we repeated the confident-error tests with Llama, Gemma and the generator itself. The generator judge has the same weights but runs on a different deployment with the judge's prompt; the planned smaller same-family judge (Qwen3-30B) could not be run because its only provider with token probabilities rate-limited every request. The three open-weight judges ran in fp8 on one provider and give token-level probabilities, while Jev returns rounded probabilities from two runs a day apart, so we compare them only by rankings. They were run only on the unanimous items, without reworded questions.
\item \textbf{Mixed factors in the judge comparison.} Within each family, the larger judge also ran at lower precision, and the two Gemma judges come from different model generations. The two large judges also differ in size (70B and 31B). Reworded questions were not run for the Llama judges.
\item \textbf{Consequence checks not yet reviewed.} $I$ depends on consequence checks that people have not yet reviewed (planned: 100 items, at least 90\% must be acceptable). Q3 scores are also mostly near the top of the scale, with many ties.
\item \textbf{A choice made after seeing results, and few samples.} Version Q2-blind missed one of its pilot criteria, which required $\rho(\text{Q1}, \text{Q2}) \le 0.50$ (observed: 0.58 on the pilot, 0.48 on the full pool). We kept it because that criterion was designed to detect leakage, which Q2-blind rules out by design; the decision was made after seeing the result, so the pre-registered Q2-vis is reported alongside throughout. With five samples per item, ``consistent'' means all five answers agree.
\item \textbf{One domain, one task type.} All results come from financial question answering with short numeric or text answers. Long free-form outputs, such as reports or code, may leak in different ways, and the size of each effect elsewhere is untested.
\item \textbf{Exploratory results.} The judge comparison and the confident-error analysis were not part of our pre-registered hypotheses, although their designs were fixed in code before any real scores existed.
\end{itemize}

\section{Data}
\label{app:data}

\paragraph{Sources and exclusions.} We load the FinQA (6,251) and TAT-QA (13,215) training sets. We remove exact duplicates (FinQA 57, TAT-QA 5), items over the 2,048-token budget (49 and 48) and TAT-QA items whose derivation does not re-evaluate to the gold answer (38). FinQA programs are re-executed with the official executor; TAT-QA derivations are re-evaluated with an evaluator that accepts accounting negatives; spans are checked for presence in the context; counts are checked as counts. No pool item shares its context with a dev, test or demonstration item. The full-pool scoring runs cover 19,269 originals and 1,000 negatives. 

\begin{figure*}[t]
\centering
\includegraphics[width=0.9\textwidth]{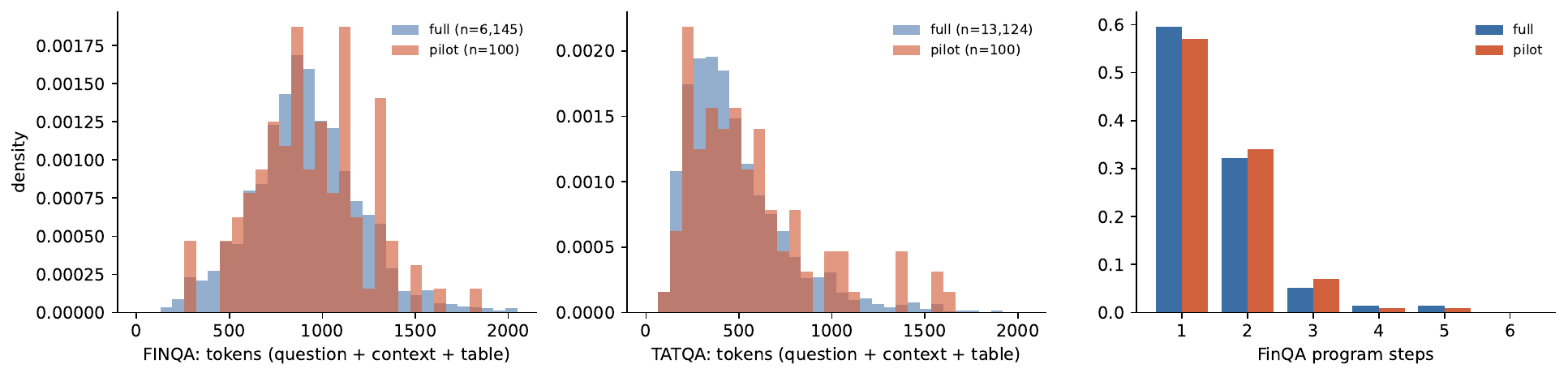}
\caption{Item length in tokens (question, context and table) for FinQA and TAT-QA, and the number of operations in FinQA programs. Full pool and the 200-item pilot.}
\label{fig:app-lengths}
\end{figure*}

\paragraph{Composition.} Table~\ref{tab:app-composition} gives the answer types. FinQA is almost entirely arithmetic and dominated by division; TAT-QA is mostly text spans. FinQA items are about twice as long as TAT-QA items (median 899 vs 415 tokens; 5th-95th percentiles 436-1,374 and 166-1,013). About 60\% of FinQA programs have one operation, 32\% two, and 8\% three or more (Figure~\ref{fig:app-lengths}). The 19,269 items come from only 4,287 distinct contexts (mean 4.5 questions per context, maximum 8), so items are not fully independent. Our bootstrap resamples original/negative pairs, not contexts, and its intervals may therefore be somewhat too narrow.

\begin{table}[h]
\centering
\small
\begin{tabular}{llrr}
\toprule
Dataset & Answer type & $n$ & \% \\
\midrule
FinQA & divide & 3,980 & 64.8 \\
 & subtract & 1,073 & 17.5 \\
 & add & 486 & 7.9 \\
 & multiply & 301 & 4.9 \\
 & greater (yes/no) & 122 & 2.0 \\
 & table operations (lookup) & 183 & 3.0 \\
\midrule
TAT-QA & arithmetic & 5,484 & 41.8 \\
 & count & 304 & 2.3 \\
 & span (lookup) & 5,703 & 43.5 \\
 & multi-span (lookup) & 1,633 & 12.4 \\
\bottomrule
\end{tabular}
\caption{Answer types in the verified pool (FinQA: final program operation).}
\label{tab:app-composition}
\end{table}

\paragraph{Constructed wrong answers.} The 1,000 negatives are stratified by dataset and answer type (FinQA arithmetic 309, lookup 10; TAT-QA arithmetic 300, lookup 381). By kind: $\times$0.5 (145), $\times$0.8 (131), $\times$1.25 (149), $\times$2 (160), sign flip (181), span swap (222), yes/no flip (7) and table-value swap (5). Every wrong answer is confirmed not to match the gold under the answer matcher.

\paragraph{Consequence checks.} Each item gets one statement that must hold if its stated answer holds (direction, ordering, total or magnitude). Templates over the gold program cover 98.9\% of FinQA arithmetic items; the remaining items get a check written by Qwen3-235B. 14 of 20,269 targets were dropped after two failed generation attempts. For Jev, Q3 correlates with $R$ at 0.23 on items with template checks and 0.06 on items with LLM-written checks, so most of Q3's small link with $R$ comes from the templates.

\section{Measurement Quality and Cost}
\label{app:measurement}

\paragraph{Report costs.} The four-judge comparison cost \$2.76 in API calls (6.2M input tokens per judge for the core questions). The 15,000 samples from the strong model cost \$2.23, and the three extra judges on the unanimous items \$1.92 together (4.8-5.4M input tokens each). Scoring the full pool with Jev took 23.6M (Q2-vis) and 42.1M (Q2-blind) input tokens. 

\paragraph{Jev.} The intraclass correlation (ICC) of a single call is about 0.99, and asking all six questions in one request instead of separately does not shift the answers (Wilcoxon signed-rank test, $p = 0.88$). Table~\ref{tab:app-jev-runs} reports the repeat checks for every Jev run. In each run, 200 items were scored twice; the mean absolute difference stayed below the pre-set tolerance of 0.017, so every run used single scoring. Batching all questions in one request changed scores by about as much as repeating the same request did, and never by more than the allowed margin (0.022-0.026). Jev rounds probabilities to 0.01. The tolerance was raised from 0.01 to 0.017 after the pilot (pilot repeat difference 0.016); we report this as a pilot-informed change.

\begin{table}[h]
\centering
\small
\setlength{\tabcolsep}{3.5pt}
\begin{tabular}{lrrrr}
\toprule
Run & repeat $|\Delta P|$ & batched $-$ single & requests & tokens (M) \\
\midrule
Pilot Q2-vis & 0.016 & 0.015 & 299 & 0.38 \\
Pilot Q2-inst & 0.016 & 0.017 & 299 & 0.39 \\
Pilot Q2-blind & 0.015 & 0.016 & 499 & 0.60 \\
Full Q2-vis & 0.012 & 0.012 & 20,255 & 23.59 \\
Full Q2-blind & 0.012 & 0.012 & 39,515 & 42.14 \\
\bottomrule
\end{tabular}
\caption{Jev scoring runs. Q2-blind sends two requests per item; the answer-free one is shared by an original and its negative.}
\label{tab:app-jev-runs}
\end{table}

\paragraph{Open-weight judges.} One provider served all four open-weight judges through OpenRouter, with no fallback providers; the small models ran at 16-bit precision (bf16) and the large ones at 8-bit precision (fp8). The three judges of the confident errors (Llama 3.3 70B, Gemma 4 31B and Qwen3-235B) all ran in fp8 on the same provider. Table~\ref{tab:app-judge-quality} reports format and stability checks. No probability was missing. The share of probability mass on yes/no tokens was essentially 1 for every judge except Llama 70B, whose first token was something else in 0.1\% of requests (minimum mass 0.23); its $P(\text{yes})$ is renormalised over the yes/no mass. The judges differ strongly in their base rate of ``yes'': Gemma 4B says yes to 89\% of questions and Llama 3B to 31\%, so raw probabilities cannot be compared across judges. Mean repeat differences are small, but the large fp8 judges occasionally flip an answer between identical requests at temperature 0 (maximum difference 0.81 and 0.99). Repeat checks should therefore report the maximum, not only the mean.

\begin{table*}[t]
\centering
\small
\begin{tabular}{llrrrrrrr}
\toprule
Judge & Precision & Requests & min yes/no mass & ``yes'' \% & repeat $|\Delta P|$ mean & repeat $|\Delta P|$ max & tokens (M) & cost (\$) \\
\midrule
Llama 3.2 3B & bf16 & 8,955 & 0.984 & 31.3 & 0.007 & 0.061 & 6.18 & 0.31 \\
Llama 3.3 70B & fp8 & 8,955 & 0.234 & 64.2 & 0.019 & 0.808 & 6.18 & 0.81 \\
Gemma 3 4B & bf16 & 17,910 & 1.000 & 89.5 & 0.003 & 0.440 & 13.61 & 0.35 \\
Gemma 4 31B & fp8 & 17,910 & 1.000 & 67.5 & 0.013 & 0.991 & 13.68 & 1.29 \\
\bottomrule
\end{tabular}
\caption{Format and stability of the open-weight judges. The Gemma judges also answered the paraphrased questions, hence twice the requests. Repeat differences are over 987 (Llama) and 1,974 (Gemma) repeated scores.}
\label{tab:app-judge-quality}
\end{table*}

\paragraph{Judges of the confident errors.} Llama 3.3 70B, Gemma 4 31B and Qwen3-235B each sent 6,351 distinct requests on the 1,730 unanimous items (Q1 on the gold, Q2 Q2-blind, Q3, and Q1 on Qwen's answer). No probability was missing; Llama's first token was not yes/no in 0.1\% of requests (minimum yes/no mass 0.025), and the other two always answered yes/no. Repeat differences were small (mean $|\Delta P| \le 0.010$ in both arms). Each run used 4.8-5.4M input tokens and cost \$0.57-0.75. When Qwen's answer equals the gold string (569 correct items), the two Q1 requests are identical and were sent once, so the two ratings coincide there by construction; this never affects CBI items.

\paragraph{Strong model.} The 15,000 Qwen3-235B calls cost \$2.23 (12.1M input and 2.1M output tokens, about \$0.0007 per item) and took 5.2 hours. The median completion was 125 tokens, and 1.7\% reached the 512-token cap. Unparsed answers were 0.46\% overall and at most 1.4\% in any stratum, so format failures cannot pass for disagreement.

\section{Question Versions in Detail}
\label{app:battery}

\begin{figure*}[t]
\centering
\includegraphics[width=0.85\textwidth]{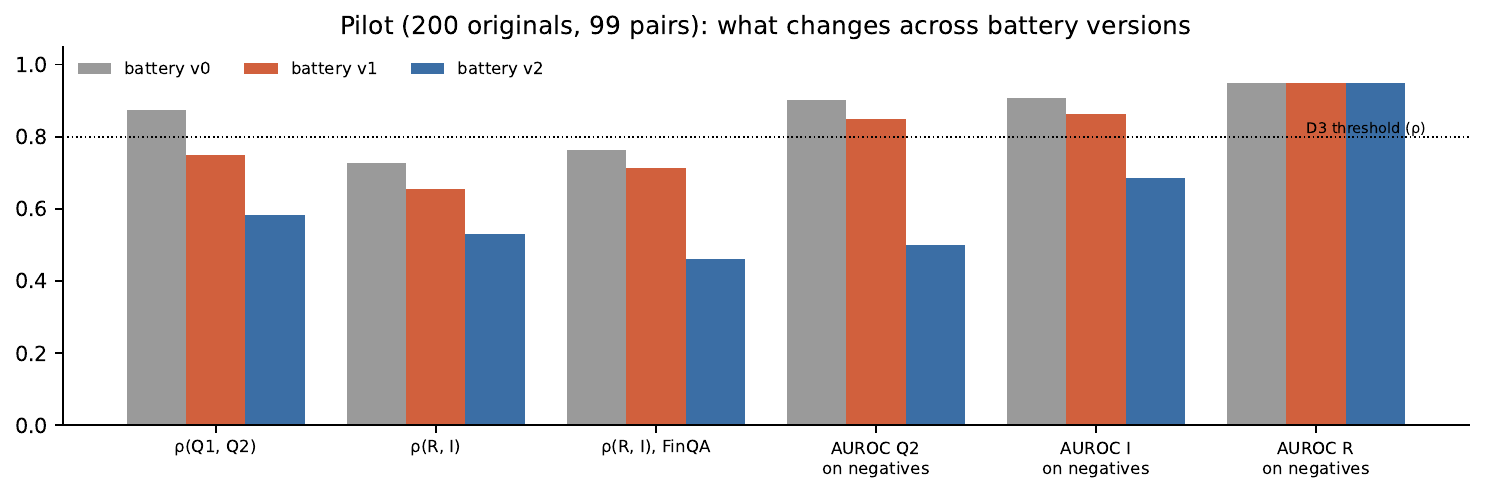}
\caption{Pilot comparison of the three question versions for Jev. Rewording (Q2-inst) lowers the coupling a little; hiding the answer (Q2-blind) removes the leakage. $R$'s AUROC is unaffected. The dotted line marks the 0.8 threshold above which the protocol treated $R$ and $I$ as inseparable.}
\label{fig:app-pilot}
\end{figure*}

\paragraph{Pilot criteria.} Before testing Q2-inst and Q2-blind on the 200-item pilot, we fixed four criteria for an acceptable determinacy question: C1, Q2's AUROC on wrong answers $\le 0.75$ (for Q2-blind: Q2 identical within every pair); C2, $\rho(\text{Q1}, \text{Q2}) \le 0.50$; C3, enough spread (SD $\ge 0.10$, at most 20\% of items at $\ge 0.99$); and C4, paraphrase agreement $\ge 0.70$. Table~\ref{tab:app-battery} gives the outcome and the full-pool values; Figure~\ref{fig:app-pilot} summarises the pilot. Q2-vis failed C1 and C2, Q2-inst failed C1 and C2, and Q2-blind failed only C2 (0.58), which it meets on the full pool (0.48 [0.47, 0.50]). The pilot balanced the two datasets 50/50, while the full pool is two-thirds TAT-QA, where the coupling is weaker.

\begin{table*}[t]
\centering
\small
\adjustbox{max width=\linewidth}{
\begin{tabular}{lccccc}
\toprule
 & \multicolumn{3}{c}{Pilot (200 originals, 99 pairs)} & \multicolumn{2}{c}{Full pool (19,258 originals, 997 negatives)} \\
\cmidrule(lr){2-4}\cmidrule(lr){5-6}
Measure & Q2-vis & Q2-inst & Q2-blind & Q2-vis & Q2-blind \\
\midrule
C1: AUROC of Q2 on wrong answers & 0.90 \ding{55} & 0.85 \ding{55} & 0.50 (identical) \ding{51} & 0.92 & 0.50 \\
C2: $\rho(\text{Q1}, \text{Q2})$ & 0.87 \ding{55} & 0.75 \ding{55} & 0.58 \ding{55} & 0.82 & 0.48 \\
C3: SD of Q2 / share $\ge 0.99$ & 0.22 / 0\% \ding{51} & 0.20 / 0\% \ding{51} & 0.20 / 0\% \ding{51} & 0.21 / 1.4\% & 0.18 / 0\% \\
C4: $\rho(\text{Q2}, \text{Q2}')$ & 0.95 \ding{51} & 0.95 \ding{51} & 0.97 \ding{51} & 0.94 & 0.95 \\
\midrule
$\rho(R, I)$ (FinQA / TAT-QA) & 0.73 (0.76 / 0.60) & 0.66 (0.71 / 0.47) & 0.53 (0.46 / 0.45) & 0.67 (0.80 / 0.56) & 0.46 (0.52 / 0.36) \\
$\rho(\text{Q2}, \text{Q3})$ & 0.18 & 0.13 & 0.09 & 0.21 & 0.16 \\
AUROC of $R$ / $I$ / Q3 & 0.95 / 0.91 / 0.70 & 0.95 / 0.86 / 0.69 & 0.95 / 0.69 / 0.69 & 0.94 / 0.93 / 0.75 & 0.94 / 0.71 / 0.75 \\
Median Q2 (originals) & 0.87 & 0.77 & 0.83 & 0.91 & 0.86 \\
$\rho(R, R')$ / $\rho(I, I')$ & 0.95 / 0.96 & 0.95 / 0.97 & 0.95 / 0.97 & 0.92 / 0.94 & 0.92 / 0.96 \\
\midrule
Outcome & pre-registered & rejected & primary (C2 exception) & sensitivity & primary \\
\bottomrule
\end{tabular}
}
\caption{Jev under the three question versions. Pilot outcomes are judged against criteria C1-C4, fixed before each test. Pilot correlations have wide intervals (e.g.\ Q2-blind's $\rho(\text{Q1}, \text{Q2})$: [0.48, 0.67]).}
\label{tab:app-battery}
\end{table*}

\begin{figure}[h]
\centering
\includegraphics[width=\columnwidth]{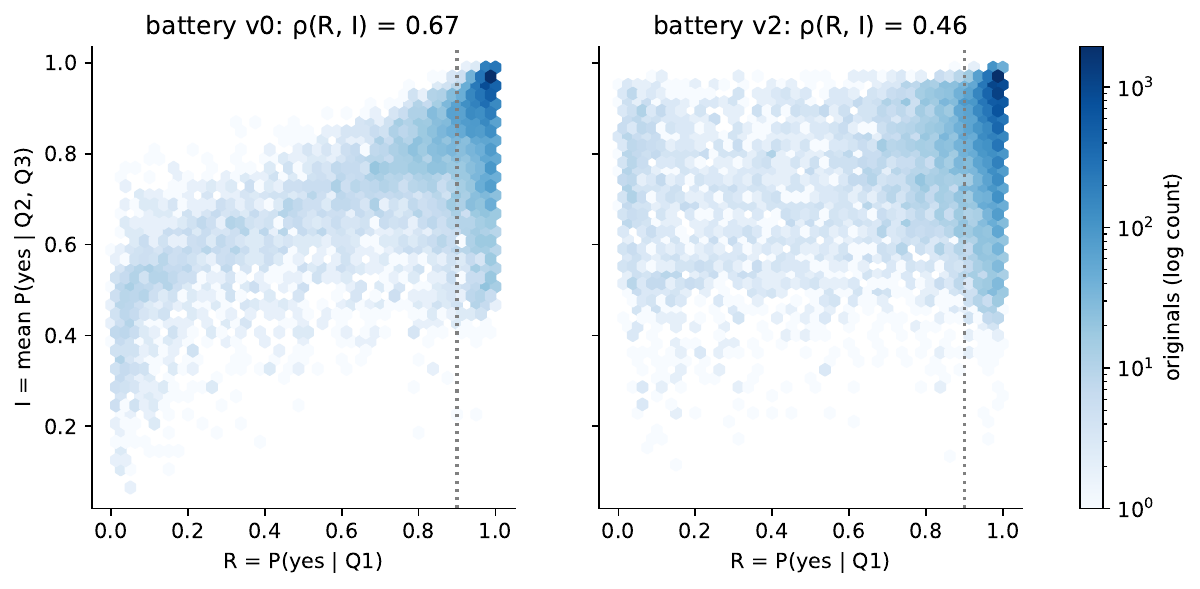}
\caption{$R$ against $I$ on the full pool (19,258 originals; log-scaled counts). Left: Q2-vis; right: Q2-blind. The dotted line marks $R = 0.9$.}
\label{fig:app-RvsI}
\end{figure}

\paragraph{The joint distribution of $R$ and $I$.} Figure~\ref{fig:app-RvsI} shows the full pool under Q2-vis and Q2-blind. Under Q2-vis, items with low $R$ also have low $I$, so the two scores move together along the diagonal. Under Q2-blind, $I$ spreads across its range at every level of $R$. Most items sit at $R \ge 0.9$ under both versions (FinQA 59\%, TAT-QA 86\%).

\section{Three Definitions of Implication}
\label{app:idef}

Every result that uses $I$ is reported under three definitions fixed before any measurement: the primary $I$ (Q2-blind, mean of Q2 and Q3), $I_{\text{Q2-vis}}$ (the pre-registered version) and $I_{\text{Q3}}$ (Q3 only, which does not depend on the version). In these results, we also use a signal from outside the judge: how often the strong model reproduces the gold answer in its five samples (sc\_acc). Table~\ref{tab:app-idef} compares them. $I_{\text{Q3}}$ is nearly independent of $R$ ($\rho = 0.18$), but it sits near its ceiling: 61\% of originals score $\ge 0.95$ and only 98 distinct values occur. Table~\ref{tab:app-overlap} shows how much the version changes the selected items.

\begin{table}[h]
\centering
\small
\setlength{\tabcolsep}{3.5pt}
\adjustbox{max width=\linewidth}{
\begin{tabular}{lccc}
\toprule
 & $I$ (Q2-blind) & $I_{\text{Q2-vis}}$ & $I_{\text{Q3}}$ \\
\midrule
$\rho(R, I)$, all & 0.46 & 0.67 & 0.18 \\
$\rho(R, I)$, FinQA / TAT-QA & 0.52 / 0.36 & 0.80 / 0.56 & 0.34 / 0.18 \\
AUROC on wrong answers & 0.71 & 0.93 & 0.75 \\
$\rho(I, I')$ (paraphrase) & 0.96 & 0.94 & 0.92 \\
Median [IQR] & 0.89 [0.78, 0.94] & 0.92 [0.79, 0.96] & 0.96 [0.88, 0.98] \\
Share $\ge 0.95$ & 21\% & 35\% & 61\% \\
Distinct values & 159 & 176 & 98 \\
$\rho(I, \text{sc\_acc})$ & 0.24 & 0.29 & 0.19 \\
\bottomrule
\end{tabular}
}
\caption{The three definitions of $I$ for Jev on the full pool. The last row is on the 3,000-item self-consistency subsample.}
\label{tab:app-idef}
\end{table}

\begin{table}[h]
\centering
\small
\setlength{\tabcolsep}{3pt}
\adjustbox{max width=\linewidth}{
\begin{tabular}{llcccc}
\toprule
 & Items & $\rho$ & top 20\% & median side & quintile \\
\midrule
FinQA & all (6,143) & 0.80 & 61\% & 84\% & 50\% \\
 & $R \ge 0.9$ (3,491) & 0.78 & 56\% & 80\% & 48\% \\
TAT-QA & all (13,115) & 0.86 & 68\% & 85\% & 58\% \\
 & $R \ge 0.9$ (11,116) & 0.86 & 68\% & 84\% & 56\% \\
\bottomrule
\end{tabular}
}
\caption{Agreement between $I_{\text{Q2-vis}}$ and the primary $I$: rank correlation, and the share of items in the same top 20\%, on the same side of the median, and in the same fifth. For $I_{\text{Q3}}$, only 34\% (FinQA) and 40\% (TAT-QA) of the top-20\% items within $R \ge 0.9$ coincide with the primary $I$'s, and tie-breaking fills 100\% and 71\% of the slots.}
\label{tab:app-overlap}
\end{table}

\section{Judge Comparison in Detail}
\label{app:judges}

Table~\ref{tab:app-judges} collects the measures not shown in the main text. Three points add to it. (1)~The rewording Q2-inst is unreliable as well as weak. It lowers $\rho(\text{Q1}, \text{Q2})$ for three judges but not for Gemma 4B (0.86), and its paraphrase agreement for Gemma 31B is only 0.76. (2)~The consequence question sits at its ceiling for most open-weight judges: 86-95\% of originals receive $P(\text{yes}) \ge 0.99$ from Llama 70B and both Gemma judges, against 12\% for Jev. Llama 3B is the exception, hovering near 0.6. Q3 still responds to wrong answers (AUROC 0.63-0.80) because each negative's check is regenerated from its own wrong answer; this is not leakage. Its relation to Q1 depends on the judge ($\rho = 0.05$-$0.43$). (3)~Hiding the answer lowers $I$'s AUROC on wrong answers for every judge (by 0.06-0.22), as the definition of $I$ as implication given a true answer requires.

\begin{table*}[t]
\centering
\small
\adjustbox{max width=\linewidth}{
\begin{tabular}{lccccc}
\toprule
 & Llama 3.2 3B & Llama 3.3 70B & Gemma 3 4B & Gemma 4 31B & Jev \\
\midrule
AUROC of $R$, FinQA / TAT-QA & 0.54 / 0.75 & 0.76 / 0.93 & 0.55 / 0.78 & 0.79 / 0.93 & 0.89 / 0.96 \\
AUROC of Q2: Q2-vis $-$ Q2-inst & 0.03 [0.02, 0.04] & 0.02 [0.01, 0.02] & $-$0.02 [$-$0.02, $-$0.01] & 0.06 [0.05, 0.06] & - \\
Leakage index $L$ under Q2-inst & 0.44 & 0.90 & 0.85 & 0.85 & - \\
$\rho(\text{Q1}, \text{Q2})$ under Q2-inst & 0.52 & 0.74 & 0.86 & 0.70 & - \\
$\rho(R, I)$ under Q2-inst & 0.33 & 0.68 & 0.76 & 0.62 & - \\
$\rho(R, I)$ Q2-vis $\to$ Q2-blind, FinQA & 0.58 $\to$ 0.42 & 0.84 $\to$ 0.55 & 0.70 $\to$ 0.50 & 0.93 $\to$ 0.54 & 0.81 $\to$ 0.47 \\
$\rho(R, I)$ Q2-vis $\to$ Q2-blind, TAT-QA & 0.52 $\to$ 0.40 & 0.63 $\to$ 0.39 & 0.70 $\to$ 0.44 & 0.58 $\to$ 0.34 & 0.56 $\to$ 0.36 \\
\midrule
AUROC of Q3 on wrong answers & 0.63 & 0.80 & 0.66 & 0.72 & 0.75 \\
$\rho(\text{Q1}, \text{Q3})$ & 0.14 & 0.43 & 0.43 & 0.05 & 0.14 \\
Share of originals with Q3 $\ge 0.99$ & 0.1\% & 86\% & 95\% & 93\% & 12\% \\
AUROC of $I$: Q2-vis $\to$ Q2-blind & 0.65 $\to$ 0.60 & 0.86 $\to$ 0.73 & 0.68 $\to$ 0.63 & 0.89 $\to$ 0.70 & 0.93 $\to$ 0.71 \\
\midrule
$\rho(R, R')$ & - & - & 0.96 & 0.92 & 0.93 \\
$\rho(\text{Q2}, \text{Q2}')$ Q2-vis / Q2-inst / Q2-blind & - & - & 0.90 / 0.85 / 0.70 & 0.94 / 0.76 / 0.89 & 0.94 / - / 0.96 \\
$\rho(\text{Q3}, \text{Q3}')$ & - & - & 0.74 & 0.77 & 0.91 \\
\bottomrule
\end{tabular}
}
\caption{Further judge comparison measures on the 995 pairs (AUROCs) and their originals (correlations). Paraphrases were not run for the Llama judges, and Jev's Q2-inst was tested only on the pilot. Intervals: paired bootstrap.}
\label{tab:app-judges}
\end{table*}

\section{Self-Consistency of the Strong Model}
\label{app:sc}

\begin{figure}[h]
\centering
\includegraphics[width=\columnwidth]{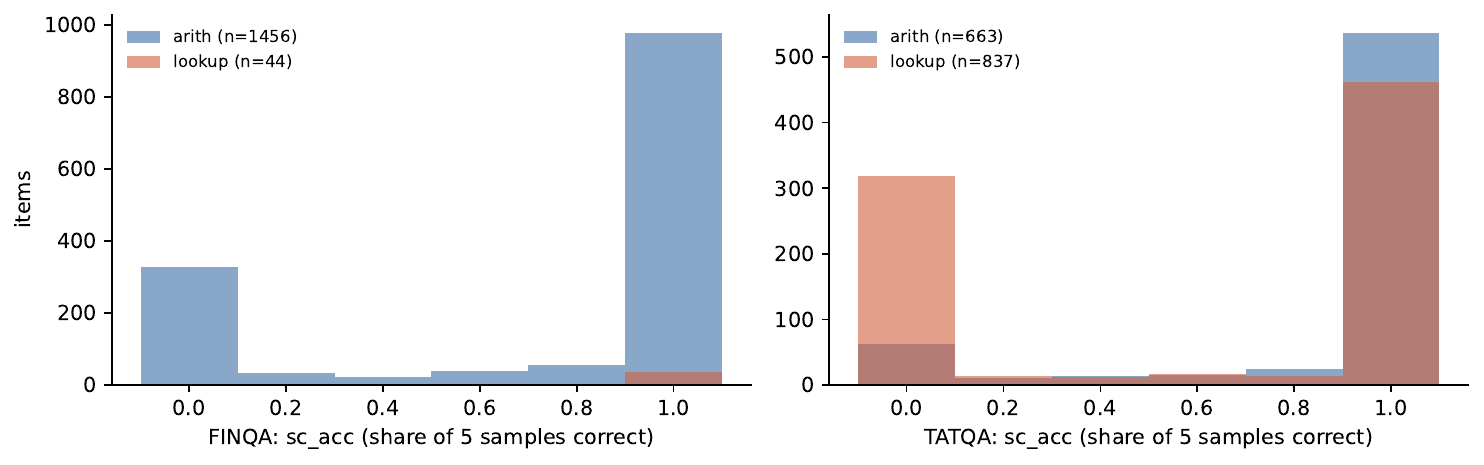}
\caption{Distribution of sc\_acc, the share of five samples matching the gold (exact matching), by dataset and answer type. Most items are answered correctly all five times or never.}
\label{fig:app-scdist}
\end{figure}

\paragraph{Accuracy by stratum.} Qwen3-235B is highly consistent: the mean share of samples giving the modal answer is 0.92, and per-item accuracy is nearly binary (Figure~\ref{fig:app-scdist}). Table~\ref{tab:app-sc} breaks accuracy down by stratum. Under exact matching, TAT-QA lookup looks much harder than the rest (0.59), but most of the gap is the matcher (Table~\ref{tab:app-matcher}). Among TAT-QA lookup answers that exact matching rejects, 18.5\% are numerically equivalent to the gold, 27.7\% are near-verbatim (token-F1 $\ge$ 0.8), and only 12.7\% share no token with it. Typical cases are a different number format (gold ``NT\$3,815 million'', answer ``3,815,000,000''), the key value extracted from a longer gold span, and multi-span answers joined by words.

\begin{table}[h]
\centering
\small
\setlength{\tabcolsep}{3.5pt}
\begin{tabular}{llrccc}
\toprule
Dataset & Type & $n$ & sc\_acc & all 5 right & none right \\
\midrule
FinQA & arith & 1,456 & 0.73 & 0.67 & 0.23 \\
 & lookup & 44 & 0.92 & 0.84 & 0.02 \\
TAT-QA & arith & 663 & 0.86 & 0.81 & 0.09 \\
 & lookup & 837 & 0.59 & 0.55 & 0.38 \\
\midrule
All & & 3,000 & 0.72 & 0.67 & 0.24 \\
\bottomrule
\end{tabular}
\caption{Self-consistency accuracy by stratum (exact matching). By FinQA operation, accuracy is lowest for add (0.57), multiply (0.57) and subtract (0.63), and highest for table operations (0.80-0.97).}
\label{tab:app-sc}
\end{table}

\begin{table}[h]
\centering
\small
\setlength{\tabcolsep}{3.5pt}
\adjustbox{max width=\linewidth}{
\begin{tabular}{lccc}
\toprule
 & exact & + numeric & + token-F1 $\ge$ 0.8 \\
\midrule
Mean sc\_acc & 0.72 & 0.74 & 0.78 \\
TAT-QA lookup sc\_acc & 0.59 & 0.66 & 0.74 \\
$\rho(R, \text{sc\_acc})$ & 0.30 & 0.33 & 0.38 \\
AUROC of $R$ $\to$ modal correct & 0.68 & 0.70 & 0.74 \\
\bottomrule
\end{tabular}
}
\caption{Effect of the answer matcher. More lenient matching raises accuracy only for text answers and strengthens the agreement between $R$ and self-consistency without changing its direction.}
\label{tab:app-matcher}
\end{table}

\begin{figure*}[t]
\centering
\includegraphics[width=0.85\textwidth]{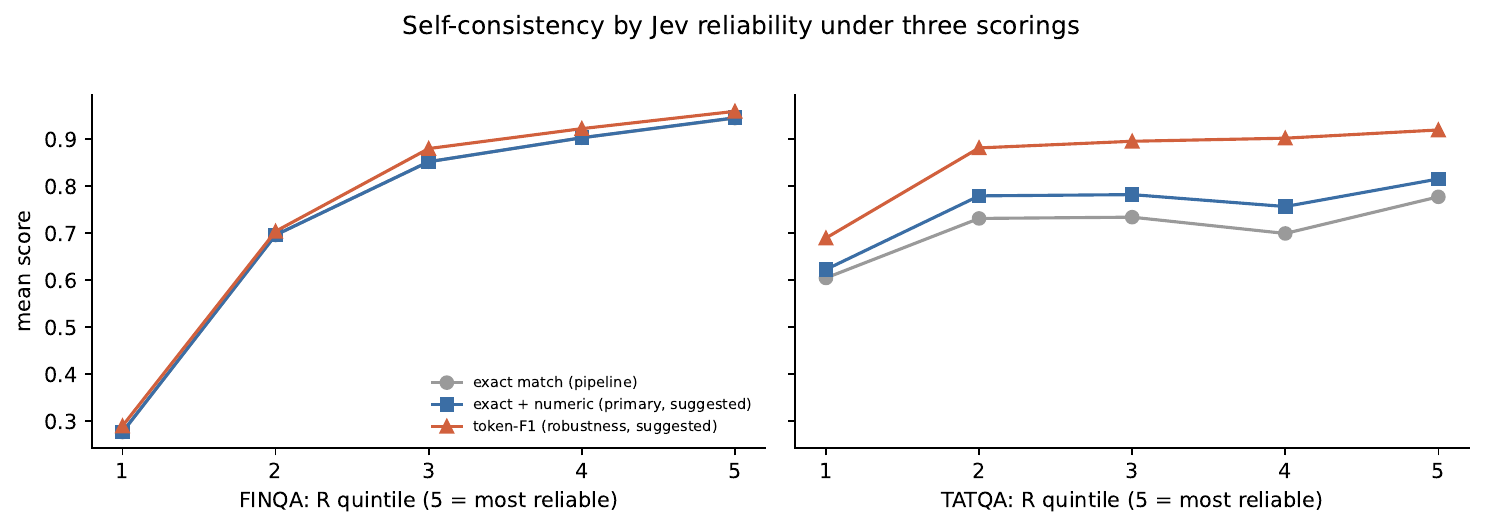}
\caption{Mean self-consistency accuracy by fifth of Jev's $R$ (within dataset; 5 = most reliable), under three answer matchers. FinQA rises steadily under every matcher; on TAT-QA the matchers shift the level but leave the trend flat.}
\label{fig:app-quintile}
\end{figure*}

\paragraph{Agreement between $R$ and self-consistency.} Table~\ref{tab:app-a4} and Figure~\ref{fig:app-quintile} break down the agreement reported in the main text. On FinQA, the mean sc\_acc rises steadily from 0.28 in the lowest fifth of $R$ to 0.95 in the highest. On TAT-QA the trend is flat and not monotone, because $R$ is compressed: its median is 0.96-0.99 in quintiles 2-5. The agreement comes from arithmetic items ($\rho = 0.51$); on lookup items it is nearly absent ($\rho = 0.06$). The paraphrased $R'$ gives the same picture.

\begin{table}[h]
\centering
\small
\begin{tabular}{lrcc}
\toprule
Subset & $n$ & $\rho(R, \text{sc\_acc})$ & AUROC of $R$ \\
\midrule
All & 3,000 & 0.30 [0.27, 0.33] & 0.68 [0.65, 0.70] \\
FinQA & 1,500 & 0.55 [0.52, 0.59] & 0.85 [0.82, 0.87] \\
TAT-QA & 1,500 & 0.13 [0.08, 0.18] & 0.57 [0.54, 0.60] \\
Arithmetic & 2,119 & 0.51 [0.48, 0.54] & 0.84 [0.82, 0.86] \\
Lookup & 881 & 0.06 [$-$0.01, 0.12] & 0.53 [0.49, 0.57] \\
\bottomrule
\end{tabular}
\caption{Agreement between Jev's $R$ and the strong model's self-consistency (exact matching). AUROC: $R$ predicting a correct modal answer.}
\label{tab:app-a4}
\end{table}

\section{Confident Errors in Detail}
\label{app:cbi}

\paragraph{Comparison with the earlier study.} Table~\ref{tab:cbi} sets our CBI rates against those of \citet{zhang2026cbi}. Our CBI share of all items is higher (9.4\% against 5.24\%) and our CBI share of wrong answers lower (37\% against 60.2\%); the second gap closes under a looser consistency rule (below). TAT-QA lookup accuracy is 59\% with exact matching, 66\% with numeric equivalence and 74\% with token-F1 $\ge$ 0.8, so most of the matcher's effect falls on text answers.

\begin{table}[h]
\centering
\small
\begin{tabular}{p{2.6cm}p{2.0cm}p{2.5cm}}
\toprule
Measure & \citet{zhang2026cbi} & This study \\
\midrule
CBI share of all items & 5.24\% (FinQA 7.49\%) & 9.4\% \\
CBI share of wrong answers & 60.2\% & 37\% (5 of 5); $\approx$55\% ($\ge$4 of 5) \\
Error among accepted answers & - & 16.2\% \\
Same wrong answer every time & 77.7\% & 100\% (by design) \\
CBI share by matcher & - & exact 10.3\%, numeric 9.4\%, near-verbatim 8.2\% \\
\bottomrule
\end{tabular}
\caption{Consistent-but-wrong (CBI) answers compared with \citet{zhang2026cbi} (GPT-5.5 and Claude Opus 4.5 on CFA, CMT and FinQA). This study: Qwen3-235B, five samples per item, verified gold answers, exact match plus numeric equivalence as the main answer matcher.}
\label{tab:cbi}
\end{table}

\paragraph{Quadrants by matcher and consistency rule.} Table~\ref{tab:app-quadrants} reports all four consistency-accuracy quadrants under three matchers and two consistency rules. The CBI rate falls with more lenient matching under both rules. Raising the share of CBI among wrong answers from about 37\% to about 55\% needs only the looser rule (4 of 5 agree), which brings it close to the 60\% of \citet{zhang2026cbi}. The threshold sweep under the primary matcher gives 17.0\% CBI at $t = 0.5$, 13.8\% at 0.6 and 9.4\% at every $t \ge 0.7$, because only unanimity scores above 0.69 with five samples.

\begin{table*}[t]
\centering
\small
\adjustbox{max width=\linewidth}{
\begin{tabular}{llccccc}
\toprule
Matcher & Consistency rule & consistent, right & inconsistent, right & inconsistent, wrong & CBI & CBI / wrong \\
\midrule
Exact & 5 of 5 (entropy $\ge 0.8$) & 47.4 & 25.4 & 16.9 & 10.3 & 38 \\
 & $\ge$ 4 of 5 & 59.1 & 13.7 & 12.0 & 15.2 & 56 \\
Exact + numeric (primary) & 5 of 5 & 48.3 & 26.4 & 16.0 & 9.4 & 37 \\
 & $\ge$ 4 of 5 & 60.5 & 14.1 & 11.5 & 13.8 & 55 \\
+ token-F1 $\ge$ 0.8 & 5 of 5 & 49.5 & 28.6 & 13.7 & 8.2 & 37 \\
 & $\ge$ 4 of 5 & 62.5 & 15.6 & 10.0 & 11.8 & 54 \\
\bottomrule
\end{tabular}
}
\caption{Consistency-accuracy quadrants (\% of 3,000 items) and the share of wrong answers that are CBI (\%, computed from the quadrant shares).}
\label{tab:app-quadrants}
\end{table*}

\paragraph{Where confident errors sit.} Under the primary matcher, CBI is 10.6\% of FinQA arithmetic items (16.8\% for add, 14.1\% subtract, 12.9\% multiply, 9.2\% divide) and 11.0\% of TAT-QA lookup items (14.2\% under exact matching), against 5.0\% for TAT-QA arithmetic and 2.3\% for FinQA lookup. The error rate among answers an agreement filter would accept is 19.0\% for FinQA arithmetic and 18.0\% for TAT-QA lookup.

\paragraph{Judge scores inside the unanimous stratum.} Table~\ref{tab:app-inside} lists, for each judge score, how well it separates correct unanimous items from CBI items. Two contrasts stand out. On FinQA, rating the gold separates far better than rating the model's answer (0.86 against 0.59). On TAT-QA, CBI items receive almost the same $R$ as correct items (median 0.97 against 0.98). The joint logistic model (Table~\ref{tab:app-logit}) confirms that $R$ and lookup type carry the signal, and determinacy, consequence and length add little.

\begin{table}[h]
\centering
\small
\setlength{\tabcolsep}{3.5pt}
\adjustbox{max width=\linewidth}{
\begin{tabular}{lccc}
\toprule
Score & All & FinQA & TAT-QA \\
\midrule
$R$ (gold) & 0.75 [0.71, 0.79] & 0.86 & 0.63 \\
$R'$ (gold, paraphrase) & 0.74 & 0.86 & 0.62 \\
Q2 Q2-blind (determinacy) & 0.63 & 0.60 & 0.65 \\
Q3 (consequence) & 0.64 & 0.64 & 0.65 \\
$I$ (Q2-blind) & 0.66 & 0.62 & 0.68 \\
$I_{\text{Q2-vis}}$ & 0.75 & 0.80 & 0.69 \\
\midrule
Q1 on Qwen's answer & 0.62 [0.58, 0.66] & 0.59 & 0.65 \\
Q1$'$ on Qwen's answer & 0.60 & 0.56 & 0.63 \\
\midrule
Median $R$: correct / CBI & 0.98 / 0.80 & 0.97 / 0.43 & 0.98 / 0.97 \\
\bottomrule
\end{tabular}
}
\caption{AUROC for separating correct unanimous answers (1,449) from CBI answers (281; FinQA 156, TAT-QA 125). By type, rating the gold gives 0.86 on arithmetic and 0.55 on lookup items; rating Qwen's answer gives 0.62 and 0.65. Across matchers, rating Qwen's answer gives 0.60 (exact), 0.62 (primary) and 0.64 (token-F1). Jev only; the other judges are in Table~\ref{tab:app-cbi-judges}.}
\label{tab:app-inside}
\end{table}

\begin{table*}[t]
\centering
\small
\begin{tabular}{lcccc}
\toprule
Predictor (OR per SD) & Jev & Llama 3.3 70B & Gemma 4 31B & Qwen3-235B (self) \\
\midrule
$R$ & 0.33 [0.28, 0.38] & 0.48 [0.42, 0.55] & 0.39 [0.35, 0.45] & 0.51 [0.46, 0.58] \\
Q2 Q2-blind & 0.87 [0.75, 1.01] & 1.09 [0.95, 1.25] & 1.08 [0.95, 1.23] & 0.97 [0.86, 1.09] \\
Q3 & 0.95 [0.81, 1.11] & 0.80 [0.71, 0.90] & 0.73 [0.65, 0.82] & 0.86 [0.76, 0.97] \\
log length & 0.94 [0.78, 1.14] & 0.94 [0.79, 1.13] & 0.92 [0.77, 1.10] & 0.97 [0.81, 1.16] \\
FinQA & 1.34 [0.84, 2.16] & 1.81 [1.18, 2.76] & 1.69 [1.07, 2.66] & 1.85 [1.21, 2.83] \\
Lookup & 3.69 [2.40, 5.69] & 2.86 [1.92, 4.26] & 2.96 [1.95, 4.51] & 2.68 [1.80, 3.98] \\
\midrule
Pseudo-$R^2$ & 0.24 & 0.12 & 0.19 & 0.11 \\
\bottomrule
\end{tabular}
\caption{Logistic regression of CBI (vs.\ correct) among the 1,730 unanimous items, one model per judge; odds ratios with 95\% CIs. Continuous predictors are standardised. For Jev, Q2's $p = 0.075$.}
\label{tab:app-logit}
\end{table*}

\begin{figure}[h]
\centering
\includegraphics[width=\columnwidth]{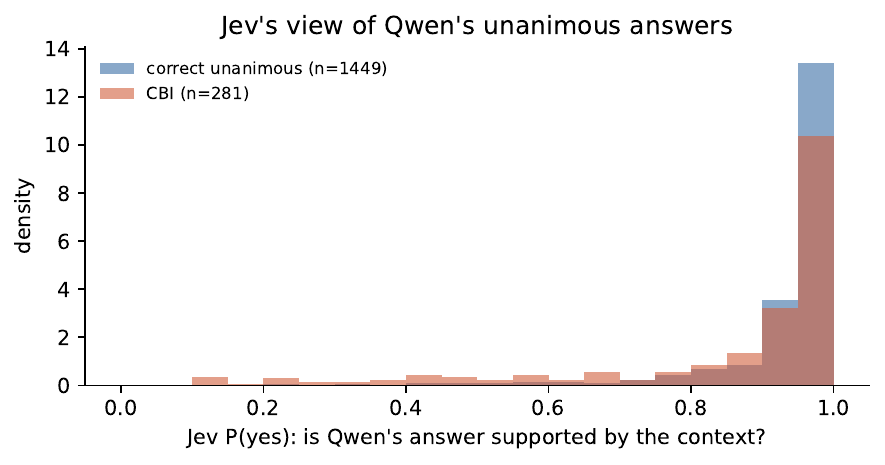}
\caption{Unanimous items only: Jev's $P(\text{supported})$ for Qwen's answer, for correct unanimous answers ($n = 1{,}449$) and CBI answers ($n = 281$). Both distributions pile up near 1.}
\label{fig:app-jev-on-qwen}
\end{figure}

\paragraph{How Jev rates the model's answers.} Among correct unanimous answers, Jev gives 84.9\% a $P(\text{supported}) \ge 0.9$ and 1.9\% a value below 0.5. Among CBI answers, the shares are 68.0\% and 10.0\% (Figure~\ref{fig:app-jev-on-qwen}). On all 2,996 items with a modal answer, not only unanimous ones, rating the model's answer separates correct from wrong modal answers with AUROC 0.65 [0.63, 0.67]. The run cost about \$0.03 (3.3M input tokens).

\paragraph{Four judges by subset.} Table~\ref{tab:app-cbi-judges} breaks the four-judge comparison down by dataset and item type. Rating the gold works on FinQA and arithmetic items for every judge and barely at all on TAT-QA and lookup items. Rating Qwen's answer is near chance in every subset for the open-weight judges. The open-weight judges compress $R$ even more than Jev: their median $R$ on CBI items is 0.99-1.00, against Jev's 0.80, so their separation comes from the minority of items they doubt. The answer-free parts of $I$ add little for any judge (Q2 Q2-blind 0.58-0.63, Q3 0.59-0.64, $I$ 0.61-0.66). In the joint regression (Table~\ref{tab:app-logit}), Q3 adds a small signal for the open-weight judges, determinacy for none.

\begin{table*}[t]
\centering
\small
\begin{tabular}{llccccc}
\toprule
Judge & Rates & All & FinQA & TAT-QA & Arithmetic & Lookup \\
\midrule
Jev & gold & 0.75 [0.71, 0.79] & 0.86 & 0.63 & 0.86 & 0.55 \\
 & Qwen's answer & 0.62 [0.59, 0.66] & 0.59 & 0.65 & 0.62 & 0.65 \\
Llama 3.3 70B & gold & 0.64 [0.60, 0.69] & 0.80 & 0.46 & 0.81 & 0.43 \\
 & Qwen's answer & 0.49 [0.45, 0.53] & 0.49 & 0.44 & 0.52 & 0.46 \\
Gemma 4 31B & gold & 0.73 [0.69, 0.76] & 0.85 & 0.59 & 0.86 & 0.54 \\
 & Qwen's answer & 0.56 [0.52, 0.60] & 0.54 & 0.56 & 0.57 & 0.57 \\
Qwen3-235B (self) & gold & 0.66 [0.62, 0.70] & 0.82 & 0.48 & 0.81 & 0.48 \\
 & Qwen's answer & 0.50 [0.46, 0.54] & 0.48 & 0.48 & 0.49 & 0.57 \\
\midrule
\multicolumn{2}{l}{$n$ (CBI)} & 1,730 (281) & 844 (156) & 886 (125) & 1,191 (188) & 539 (93) \\
\bottomrule
\end{tabular}
\caption{AUROC for separating correct unanimous answers from CBI answers, by judge and subset. Bootstrap over items, 1,000 resamples. Under exact matching and token-F1 the rating of Qwen's answer gives 0.47-0.51 (Llama), 0.54-0.57 (Gemma) and 0.47-0.50 (Qwen).}
\label{tab:app-cbi-judges}
\end{table*}

\paragraph{The generator as its own judge.} Table~\ref{tab:app-self} compares how readily each judge endorses Qwen's CBI answers, rejects the gold, and prefers Qwen's answer to the gold, with correct unanimous items as a reference. Paired over the same CBI items, the generator endorses its errors more than Jev ($+0.21$ [0.15, 0.27]) and Llama ($+0.09$ [0.05, 0.14]) but not more than Gemma ($+0.01$ [$-0.03$, 0.05]). It rejects the gold less often than Llama ($-0.11$ [$-0.16$, $-0.06$]) and Gemma ($-0.09$ [$-0.15$, $-0.04$]), and prefers its own answer exactly as often as Llama ($-0.00$ [$-0.06$, 0.05]). Llama and Qwen prefer Qwen's answer on 36\% of \emph{correct} items too, so the preference is a property of those judges, not of CBI items or of self-judging.

\begin{table}[h]
\centering
\small
\setlength{\tabcolsep}{3pt}
\adjustbox{max width=\linewidth}{
\begin{tabular}{lcccc}
\toprule
 & Jev & Llama & Gemma & Qwen (self) \\
\midrule
\multicolumn{5}{l}{\emph{CBI items (281)}} \\
Qwen's answer $\ge 0.9$ & 68\% & 80\% & 88\% & 89\% \\
Gold $< 0.5$ & 37\% & 43\% & 41\% & 32\% \\
Prefers Qwen's answer & 61\% & 68\% & 61\% & 68\% \\
\midrule
\multicolumn{5}{l}{\emph{Correct unanimous items (1,449)}} \\
Qwen's answer $\ge 0.9$ & 85\% & 88\% & 95\% & 93\% \\
Gold $< 0.5$ & 3\% & 12\% & 6\% & 6\% \\
Prefers Qwen's answer & 28\% & 36\% & 21\% & 36\% \\
\bottomrule
\end{tabular}
}
\caption{Leniency of each judge. ``Prefers'': $P$ on Qwen's answer strictly above $P$ on the gold.}
\label{tab:app-self}
\end{table}

\paragraph{Overlap between judges.} Each judge sides with Qwen against the gold on 77-101 CBI items. With Jev's 90, Llama shares 55 (Jaccard 0.44; 1.9$\times$ the overlap expected under independence), Gemma 71 (0.59; 2.2$\times$) and Qwen 51 (0.44; 2.1$\times$). All three other-family judges share 50 items (40 FinQA arithmetic, 5 TAT-QA arithmetic, 5 TAT-QA lookup), all four share 41, and at least one judge sides with Qwen on 151 of the 281. The open-weight judges agree with each other more than with Jev: Spearman $\rho$ 0.67-0.80 rating the gold and 0.57-0.77 rating Qwen's answer, against 0.45-0.49 and 0.38-0.39 with Jev. The closest pair is Llama and Qwen (0.80 and 0.77).

\paragraph{Scoring artefacts.} Among the unanimous items, 63 are wrong under exact matching but right under token-F1 (likely scoring artefacts) and 245 are wrong under every matcher. All four judges treat the likely artefacts as correct (median 0.98-1.00; 87-95\% at $\ge 0.9$), but they also endorse the clear errors (65-89\% at $\ge 0.9$). The gap between the two is largest for Jev (89\% vs.\ 65\%), smaller for Llama (89\% vs.\ 79\%) and Gemma (95\% vs.\ 87\%), and absent for the generator (87\% vs.\ 89\%).

\paragraph{Effect on data selection.} Table~\ref{tab:selection} compares the agreement filter, which keeps every item the strong model answers unanimously, with keeping the top 20\% of items by a judge score. The agreement filter keeps more than half of the items and, by definition, every CBI item, so 18.5\% of its FinQA items and 14.1\% of its TAT-QA items are ones the model gets wrong. On FinQA, the top 20\% by $R$ keeps only 5.7\% such items and 6.4\% of the CBI items, where a random 20\% would keep 20\% of them on average. On TAT-QA, where $R$ is compressed, $R$ alone does worse than the agreement filter (21.7\% wrong). As an independent check on the matcher, all four judges rate answers that exact matching rejects but near-verbatim matching accepts just like correct answers (median $P = 0.98$-$1.00$; 87-95\% score $\ge 0.9$). This is only partial evidence, because the judges also endorse many answers that are wrong under every matcher (65-89\% score $\ge 0.9$).

\begin{table}[h]
\centering
\small
\setlength{\tabcolsep}{4pt}
\begin{tabular}{lrrrr}
\toprule
 & \multicolumn{2}{c}{FinQA} & \multicolumn{2}{c}{TAT-QA} \\
\cmidrule(lr){2-3}\cmidrule(lr){4-5}
Selection & wrong & CBI kept & wrong & CBI kept \\
\midrule
Agreement filter (5 of 5) & 18.5 & 100.0 & 14.1 & 100.0 \\
Top 20\% by $R$ & \textbf{5.7} & \textbf{6.4} & 21.7 & 17.6 \\
Top 20\% by $I$ & 11.7 & 12.2 & \textbf{13.7} & \textbf{12.8} \\
\midrule
Random 20\% (expected) & - & 20.0 & - & 20.0 \\
\bottomrule
\end{tabular}
\caption{Selections on the self-consistency subsample (1,500 items per dataset; 300 per top-20\% selection; the agreement filter keeps 844 and 886 items). ``Wrong'': \% of selected items whose model answer is wrong. ``CBI kept'': \% of all CBI items that the selection retains. Descriptive; not one of the pre-registered selection conditions.}
\label{tab:selection}
\end{table}

\section{Hand Audit Protocol}
\label{app:audit}

Annotators receive the context (text and table), the question, the gold answer with the program or derivation that produced it, and the model's answer with its reasoning. They assign one of four labels (model error; scoring artefact; ambiguous question; questionable gold) and may add a note, for example on which reading of the question each answer uses. When two labels seem to apply, they choose the one that best explains the disagreement. The 60 audited CBI items oversample the cases where Jev supports only the model's answer (30 of 90), and include 26 of the 163 cases where it supports both answers and 2 each from the remaining two cells of Table~\ref{tab:joint}. Twenty items, ten from each stratum, are labelled by both annotators to measure agreement; the other 40 are split evenly between them, so each annotator labels 40. Annotators never see the stratum, any judge score or the item's identifier. The six double-labelled items on which the annotators disagree go to a third annotator, who sees both earlier labels and notes and chooses the final label.

\paragraph{Agreement.} The two annotators agree on 14 of the 20 double-labelled items (70\%; Cohen's $\kappa = 0.60$, bootstrap 95\% CI 0.33-0.85) and on 7 of 10 in each stratum. Three of the six disagreements are \emph{ambiguous question} against \emph{questionable gold}, two descriptions of a flawed item; merging these two labels gives 17 of 20 (85\%; $\kappa = 0.77$, CI 0.46-1.00). Both annotators label the same 5 items as scoring artefacts. The third annotator chose one of the two earlier labels every time (annotator 1's five times, annotator 2's once). Final labels come from one annotator for 40 items, from both in agreement for 14 and from the third annotator for 6.

\begin{table}[t]
\centering
\small
\setlength{\tabcolsep}{3pt}
\adjustbox{max width=\linewidth}{
\begin{tabular}{lccc}
\toprule
 & Only Qwen's answer & Other rows & All 281 CBI \\
 & supported ($n=30$) & ($n=30$) & (weighted) \\
\midrule
Model error & 7 (23\%) & 5 (17\%) & 19\% [9, 28] \\
Scoring artefact & 2 (7\%) & 20 (67\%) & 47\% [36, 58] \\
Ambiguous question & 4 (13\%) & 2 (7\%) & 9\% [2, 15] \\
Questionable gold & 17 (57\%) & 3 (10\%) & 25\% [17, 33] \\
\midrule
Item problem (sum of the two) & 21 (70\%) & 5 (17\%) & 34\% [24, 43] \\
\quad Wilson 95\% CI & [52, 83] & [7, 34] & \\
\bottomrule
\end{tabular}
}
\caption{Final hand-audit labels by stratum (Jev's verdicts, Table~\ref{tab:joint}) and the weighted estimate for all CBI items, with 95\% intervals.}
\label{tab:app-audit}
\end{table}

\paragraph{Label distribution.} Table~\ref{tab:app-audit} gives the final labels by stratum and the estimate for all 281 CBI items, which weights each stratum by its size (90 and 191) with a finite-population correction. Item problems are concentrated where Jev supports only Qwen's answer (21 of 30 against 5 of 30; Fisher exact $p < 0.001$), scoring artefacts in the other stratum (20 of 30 against 2 of 30; $p < 0.001$); model errors do not differ (7 against 5; $p = 0.75$). Most scoring artefacts are TAT-QA text spans (13 of 22), and most item problems are FinQA arithmetic (20 of 26).

\end{document}